\documentclass[10pt,twocolumn,letterpaper]{article}

\usepackage{cvpr}              %

\usepackage{pifont}
\usepackage{colortbl}
\usepackage{nicematrix}
\usepackage{tabularx}

\providecommand{\modelname}{GLA}
\providecommand{\boldmodelname}{\textbf{GLA}}
\newcommand{\taskname}[1]{\ifcase#1\or Pen in Drawer\or Table Bussing\or Towel Unloading\or Vegetable Collection\or Empty Dishwasher\or Basket Loading\or Toy Cleanup\or Picnic Packing\or Doll in Drawer\fi}
\newcommand{\task}[1]{T#1.~\taskname{#1}}

\definecolor{glapurple}{HTML}{9655FF}  %
\definecolor{glablue}{HTML}{5B5EF2}    %
\definecolor{glapink}{HTML}{D35FC4}    %
\iftoggle{cvprfinal}{%
  \colorlet{glatitleG}{glablue}\colorlet{glatitleL}{glapurple}\colorlet{glatitleA}{glapink}%
}{%
  \colorlet{glatitleG}{black}\colorlet{glatitleL}{black}\colorlet{glatitleA}{black}%
}
\colorlet{glatitle}{glatitleL}  %

\colorlet{glarow}{glapurple!12}
\newcolumntype{Y}{>{\centering\arraybackslash}X}

\AtEndPreamble{%
  \crefname{appendix}{Supp.}{Supp.}\Crefname{appendix}{Supplementary}{Supplementary}%
  \crefname{subappendix}{Supp.}{Supp.}\Crefname{subappendix}{Supplementary}{Supplementary}%
}

\definecolor{cvprblue}{rgb}{0.21,0.49,0.74}
\usepackage[pagebackref,breaklinks,colorlinks,allcolors=cvprblue]{hyperref}

\def\confName{CVPR}
\def\confYear{2027}

\title{A \textcolor{glatitleG}{G}eneralist via \textcolor{glatitleL}{L}atent \textcolor{glatitleA}{A}ctions for Real-World Robot Manipulation}

\author{
Jung Min Lee$^{1,2,*}$ \quad
Kyuhwan Shim$^{1,*}$ \quad
Dowon Kim$^{1}$ \quad
Jisung Kim$^{1}$ \\
Sihaeng Lee$^{1}$ \quad
Seung Hwan Kim$^{1}$ \quad
Jinhyung Kim$^{1,\dagger}$ \quad
Jungwoo Lee$^{2,\dagger}$ \\[1ex]
$^{1}$Physical Intelligence Lab, LG AI Research \quad $^{2}$Seoul National University \\
{\small $^{*}$Equal contribution \quad $^{\dagger}$Corresponding author} \\[1ex]
{Project page: \href{https://lgai-research.github.io/GLA/}{https://lgai-research.github.io/GLA/}}
}

\begin{document}

\twocolumn[{%
\renewcommand\twocolumn[1][]{#1}%
\maketitle
\vspace{-1em} %
{
    \centering
    \includegraphics[width=\textwidth]{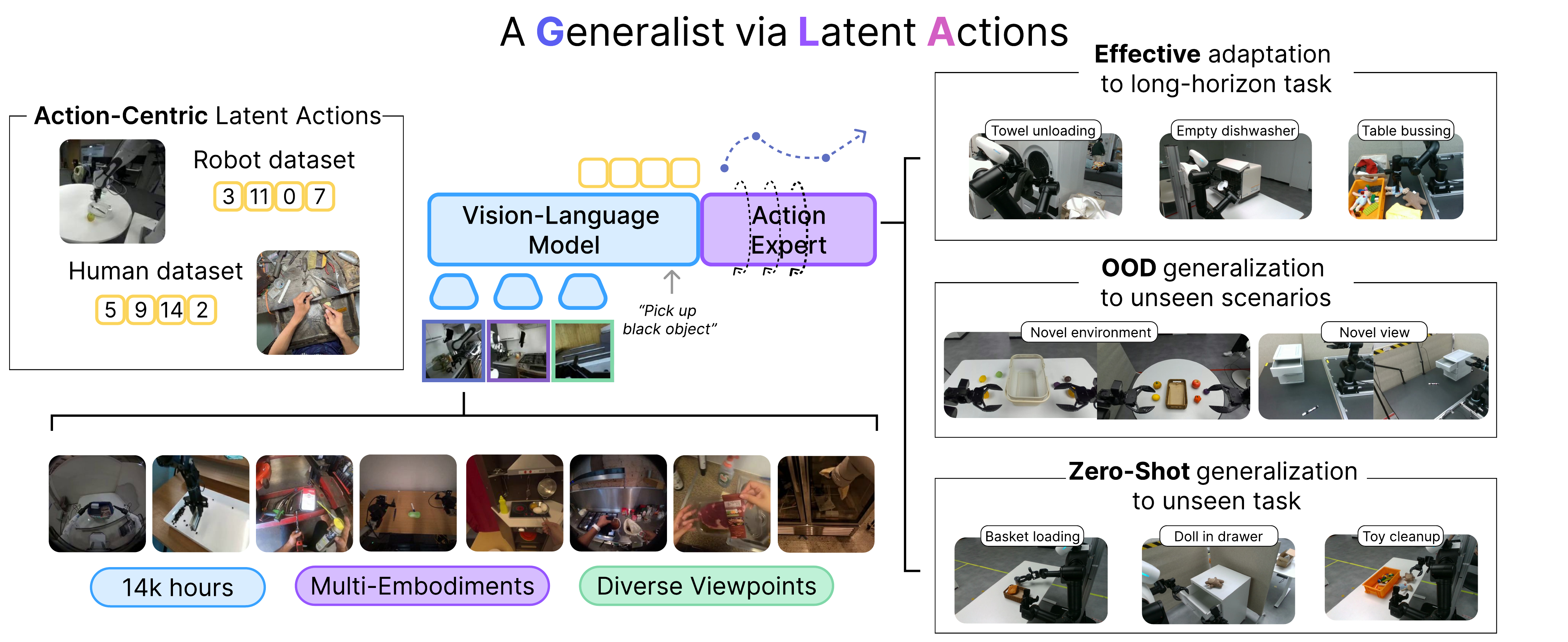}
    \captionof{figure}{
        \textbf{Overview of \boldmodelname{}.}
        Our generalist policy is trained on heterogeneous datasets including human and robot manipulation videos.
        Before pretraining \modelname{}, we first learn discrete latent actions that are task-relevant and view-consistent.
        During the pretraining of \modelname{}, a vision-language model (VLM) predicts the latent actions, and an action expert predicts the continuous actions.
        \modelname{} shows effective task-specific adaptation, maintaining its robustness to unseen task configurations.
        In addition, \modelname{} shows strong zero-shot generalization to tasks unseen during training.
    }
    \par
}
\vspace{1em}
}]

\begin{abstract}
To assist humans and perform tasks on their behalf, robots must be capable of reliable manipulation across diverse real-world environments.
Although vision-language-action (VLA) models have shown promising results toward generalist robot manipulation, they require large-scale action-labeled data, which remain expensive to collect.
We introduce \modelname{}, a VLA model pretrained on 14.1k hours of heterogeneous videos using latent action supervision.
To this end, we develop MVP-LAM v2, an extension of MVP-LAM that extracts effective training signals from heterogeneous videos.
MVP-LAM v2 learns task-relevant and view-consistent latent actions in an unsupervised manner, which are used to jointly train \modelname{} on latent action prediction and robot action prediction.
Extensive experiments demonstrate that \modelname{} achieves strong task-specific performance and improved generalization under out-of-distribution conditions.
Notably, \modelname{} also outperforms previously proposed generalist models in zero-shot evaluations on tasks and scenes unseen during training, without task-specific finetuning.
We find that effective latent action supervision from MVP-LAM v2 and large-scale pretraining beyond robot demonstrations are key to \modelname{}'s strong generalization performance.
\end{abstract}

\section{Introduction}
Generalization in real-world manipulation remains one of the most challenging problems in robotics.
General-purpose robots must perform a wide range of tasks while adapting to changes in objects, environments, and task instructions.
Unexpected events in real-world environments further complicate this challenge.
Meanwhile, recent progress in large-scale learning has demonstrated strong generalization and emergent capabilities, particularly in natural language processing and computer vision~\cite{llm_emergent, gpt2, clip}.
Inspired by these advances, recent efforts in robotics have increasingly explored vision-language-action (VLA) models~\cite{rt2,pi0.5} to implement general-purpose robot.
These models extend the large-scale learning paradigm to robot control, aiming to develop generalizable policies across diverse robot embodiments.

However, such data-driven approaches require large-scale, high-quality datasets to achieve generalizable robot control.
Ideally, these datasets should cover diverse visual observations and tasks across various environments to support broad generalization in VLA models.
Collecting robot demonstrations at scale remains challenging, as it typically requires human teleoperation, specialized hardware setups, and careful data curation~\cite{lfv_survey, droid}.
As a complementary source, web-scale human videos are widely used for VLA training~\cite{egoscale,univla}.
They capture diverse physical interactions without requiring every demonstration to be collected on the target robot and task.
However, these videos typically lack labels for supervised learning, such as joint commands, so learning from them requires extracting useful action supervision.
Existing approaches obtain such labels through human hand tracking, motion retargeting, or unsupervised latent action learning~\cite{egomimic,egoscale,lapa,univla,mvp_lam}.

Applying these approaches to heterogeneous videos, however, presents additional challenges.
Human-to-robot retargeting requires embodiment-specific kinematic information and must be adapted for each target robot, limiting scalability to heterogeneous videos and direct transfer to unseen embodiments.
While latent action learning avoids this by learning unified labels from diverse videos, the learned latent actions remain susceptible to task-irrelevant visual changes, such as camera motion and background activity~\cite{linear_lam, why_lam_fail}.
Thus, extracting compact, control-relevant representations from heterogeneous videos and using them as scalable supervision for robot learning remains challenging.

In this work, we first introduce MVP-LAM v2, an extension of MVP-LAM~\cite{mvp_lam} that enables scalable latent action learning from heterogeneous video datasets.
MVP-LAM v2 learns action-centric latent actions by reducing the influence of task-irrelevant visual changes and learning view-consistent visual changes.
We then introduce \modelname{}, a VLA pretrained on heterogeneous human and robot data.
\modelname{} consists of a pretrained vision-language model (VLM) and an action expert that predicts continuous robot action.
The VLM provides general visual and semantic knowledge acquired from large-scale vision-language pretraining, while the action expert converts this knowledge into control signals.
However, directly optimizing VLM backbones for robot actions can interfere with their pretrained vision-language capabilities~\cite{ki,vlm2vla, lap}.
To address this, we train the VLM to predict the latent actions learned by MVP-LAM v2 from both human and robot videos, while the action expert learns continuous control from action-labeled robot datasets.
This provides a unified motion-related supervision signal across heterogeneous videos.
To assess whether this unified training strategy supports generalist manipulation, we evaluate \modelname{} in terms of three key capabilities: (1) effective task-specific finetuning with limited data and computational resources, (2) robust manipulation under real-world perturbations, and (3) reliable manipulation of unseen tasks in novel environments.
Extensive real-world evaluations demonstrate that \modelname{} exhibits these capabilities, achieving the best overall performance among the previous generalist policies.

Our main contributions are summarized as follows.
First, we introduce MVP-LAM v2, a scalable unsupervised latent action learning framework that provides unified, action-related supervision across heterogeneous human and robot videos.
Second, we develop \modelname{}, a generalist VLA that integrates this latent action supervision with continuous-action learning, enabling effective pretraining from both human and robot data and improving generalization in real-world manipulation.
Third, we systematically evaluate key generalist manipulation capabilities in both simulation and real-world settings, covering multi-task performance, robustness to unseen scenarios, and zero-shot task generalization.
Across these evaluations, \modelname{} achieves the best overall performance among the baselines.

\begin{figure*}[!t]
    \centering
    \includegraphics[width=\linewidth]{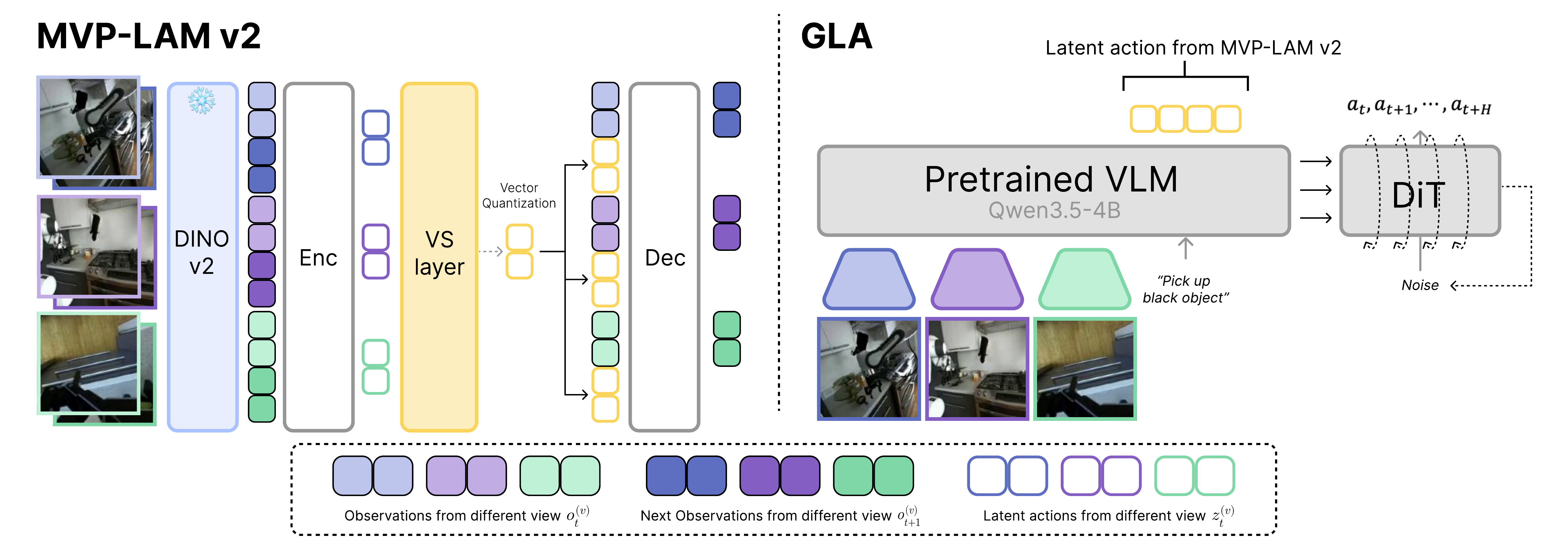}
    \caption{
        \textbf{Overview of MVP-LAM v2 and \modelname{}.}
        (Left) In Stage 2, MVP-LAM v2 learns view-consistent latent actions from multi-view video transitions through view-summarizing (VS) layers.
        (Right) \modelname{} trains the VLM to predict the latent actions from MVP-LAM v2 and to provide vision-language features that enable a diffusion transformer (DiT) to predict continuous robot actions.
        This enables unified VLA pretraining across heterogeneous human and robot videos.
    }
    \label{fig:arch}
\end{figure*}

\section{Related work}

\subsection{Generalist robot manipulation policies}

Generalist robot manipulation policies seek to learn reusable skills from diverse data and transfer them to different tasks and embodiments.
A prominent approach is to extend pretrained VLMs with robot action prediction.
$\pi_0$~\cite{pi0} first integrates a pretrained VLM with a diffusion-based head that is effective at predicting continuous and multi-modal representations such as actions.
$\pi_{0.5}$~\cite{pi0.5} further combines cross-embodiment robot data, vision-language data, and high-level task supervision to improve generalization to unseen environments.
GR00T-N1.7~\cite{gr00t} follows an architecture similar to those of previous methods and further incorporates large-scale human video pretraining based on EgoScale~\cite{egoscale}.
MolmoAct2~\cite{molmoact2} replaces the general-purpose VLM with an embodied-reasoning VLM.
These models demonstrate the effectiveness of combining pretrained VLMs with heterogeneous data for generalizable manipulation.
Our work similarly aims to pretrain a VLA on heterogeneous videos using latent action supervision.

\subsection{Learning to act from videos}
\paragraph{Explicit motion supervision.}
One approach to learning from human videos is to transfer explicit knowledge about motion.
EgoMimic~\cite{egomimic} and VITRA~\cite{vitra} combine egocentric videos with 3D hand tracking and co-train a VLA on human and robot demonstrations.
EgoScale~\cite{egoscale} scales this approach using diverse egocentric videos, estimated camera and hand motion, and retargeted hand actions.
However, these methods require embodiment-specific labeling, making it difficult to provide a unified training signal across various robot embodiments.

\paragraph{Latent action pretraining.}
Latent action models (LAMs) infer compact representations of the changes between observations, which can replace action supervision.
LAPA~\cite{lapa} learns discrete latent actions from videos and pretrains a VLM to predict them, followed by adaptation with robot action labels.
UniVLA~\cite{univla} uses a two-stage learning procedure and language conditioning to separate task-centric dynamics from task-irrelevant visual changes.
MVP-LAM~\cite{mvp_lam} uses cross-viewpoint reconstruction, requiring a latent action inferred from one viewpoint to explain the corresponding transition observed from another viewpoint.
This objective encourages the learning of action-centric latent actions by reducing the influence of viewpoint-specific visual changes.

More recent works have used latent action pretraining on large-scale video datasets to develop generalist VLA policies~\cite{villa_x, lapt}.
Although these approaches demonstrate promising performance on manipulation tasks, their evaluations primarily focus on task-specific finetuning, leaving broader generalist capabilities insufficiently examined.

\section{MVP-LAM v2}

In this section, we introduce MVP-LAM v2, a two-stage framework for learning task-centric and view-consistent latent actions.
Let $\mathcal{D}$ denote a dataset of video episodes where each episode contains $V$ synchronized viewpoints.
We denote by $I_t^{(v)}$ the image from viewpoint $v$ at timestep $t$.
Following UniVLA~\cite{univla}, we use features extracted by a frozen DINOv2 encoder
$f_\mathrm{dino}$ as observations:
\begin{equation}
    o_t^{(v)} = f_\mathrm{dino}(I_t^{(v)}).
\end{equation}
Throughout both stages, the encoder and decoder share their parameters across all viewpoints.

\subsection{Stage 1: Learning task-irrelevant latent actions}

Motivated by UniVLA~\cite{univla}, we first learn task-irrelevant latent actions for each viewpoint.
Let $E_\theta$ and $D_\theta$ denote the encoder and decoder, respectively, and let $e_\ell$ be the T5 embedding of the task description $\ell$.
The encoder predicts the task-irrelevant latent action $\xi_t^{(v)}$ from the observation transition and language embedding:
\begin{equation*}
    \xi_t^{(v)}
    = \mathrm{VQ}\left[
        E_\theta(o_t^{(v)}, o_{t+1}^{(v)}, e_\ell)
    \right],
\end{equation*}
where $\mathrm{VQ}[\cdot]$ denotes vector quantization.
We train the encoder and decoder end-to-end using the following objective:
\begin{equation*}
\begin{aligned}
    \mathcal{L}_\mathrm{stage1}(\theta)
    = \mathbb{E}_{\mathcal{D}, v} \left[
            \|o_{t+1}^{(v)}-D_\theta(o_t^{(v)}, \xi_t^{(v)}, e_\ell)\|_2^2
    \right] + \mathcal{L}_\mathrm{VQ},
\end{aligned}
\end{equation*}
where $\mathcal{L}_\mathrm{VQ}$ includes the commitment and quantization losses of VQ-VAE.

\subsection{Stage 2: Learning view-consistent latent actions}

In Stage 2, we freeze the codebook and query for task-irrelevant latent actions learned in Stage 1 and reinitialize the remaining model parameters.
For each viewpoint, we obtain $\xi_t^{(v)}$ using the frozen Stage 1 query and codebook, while the encoder produces the view-specific latent action:
\begin{equation*}
    z_t^{(v)} = E_\theta(o_t^{(v)}, o_{t+1}^{(v)}).
\end{equation*}
To learn view-consistent latent actions, we introduce view-summarizing (VS) layers that aggregate representations from different viewpoints using self-attention and a learnable query:
\begin{equation*}
    z_t =
    \mathrm{VQ}\left[
        S_\phi(
            [z_q;z_t^{(1)};\cdots;z_t^{(V)}]
        )
    \right],
\end{equation*}
where $[\cdot;\cdot]$ denotes concatenation along the sequence dimension, and $S_\phi$ denotes the VS layers.
This allows the model to aggregate view-specific latent actions from a varying number of viewpoints into a shared latent action $z_t$.
The summarized latent action $z_t$ is then used to reconstruct the next observation for \textit{each} viewpoint:
\begin{equation*}
    \hat{o}_{t+1}^{(v)}
    = D_\theta(o_t^{(v)}, z_t, \xi_t^{(v)}), \quad \forall v \in \{1, \dots, V\}.
\end{equation*}
The complete Stage 2 objective is given by:
\begin{equation*}
    \mathcal{L}_\mathrm{stage2}(\theta,\phi)
    \!=\! \mathbb{E}_{\mathcal{D}, v}
    \!\!\left[
            \|o_{t+1}^{(v)}\!-\!D_\theta(o_t^{(v)}, z_t, \xi_t^{(v)})\|_2^2
    \right] + \mathcal{L}_\mathrm{VQ}.
\end{equation*}
Here, $\mathcal{L}_\mathrm{VQ}$ includes the commitment and quantization losses from both $\xi_t^{(v)}$ and $z_t$.
The left panel of \cref{fig:arch} illustrates the overall architecture of MVP-LAM v2.
After training MVP-LAM v2, we freeze its parameters and use it as a teacher to provide latent action supervision during the pretraining of \modelname{}.
\begin{table*}[!t]
    \centering
    \caption{
        \textbf{Simulation benchmark results.}
        We report task success rates (\%) for task-specific adaptation,
        out-of-distribution (OOD) generalization, and zero-shot generalization.
        Bold and underline denote the best and second-best results in each column, respectively.
        Baselines pretrained on single-arm robot datasets are excluded from RoboCasa-GR1 Tabletop.
    }
    \label{tab:simulation_results}
    \small
    \setlength{\tabcolsep}{5pt}
    \begin{tabularx}{\textwidth}{@{}lYYYYYY@{}}
        \toprule
        & \multicolumn{2}{c}{Task-Specific Adaptation}
        & \multicolumn{2}{c}{OOD Generalization}
        & \multicolumn{2}{c}{Zero-Shot Generalization} \\
        \cmidrule(lr){2-3}
        \cmidrule(lr){4-5}
        \cmidrule(lr){6-7}
        Model
        & LIBERO
        & RoboCasa-GR1
        & LIBERO-Plus
        & LIBERO-Para
        & RoboLab-120
        & MolmoSpaces \\
        \midrule

        \multicolumn{7}{c}{\textit{Latent-Action-Based VLAs}} \\
        MVP-LAM
        & 94.1 & N/A & 46.9 & 33.2 & 0.0 & 11.3 \\
        UniVLA
        & 95.2 & N/A & 51.1 & 51.3 & 0.9 & 11.7 \\

        \midrule
        \multicolumn{7}{c}{\textit{Generalist VLAs}} \\
        $\pi_{0}$
        & 94.2 & 21.8 & 53.6 & 50.9 & 5.0 & 23.9 \\
        $\pi_{0.5}$
        & 96.9 & 31.0 & 85.7 & 71.4 & \underline{28.0} & {34.1}  \\
        GR00T-N1.6
        & \underline{97.9} & \underline{47.6} & 64.3 & 71.8 & 7.2 &  26.9 \\
        GR00T-N1.7
        & 97.0 & 44.5 & 75.9 & 71.2 & 8.6 & 30.1 \\
        MolmoAct2
        & 97.2 & 35.4 & \underline{88.5} & \underline{84.6} & 11.9 & \underline{37.7} \\

        \midrule
        \rowcolor{glarow}
        \textbf{\modelname{}}
        & \textbf{99.2}
        & \textbf{60.8}
        & \textbf{92.9}
        & \textbf{85.0}
        & \textbf{29.2}
        & \textbf{43.1} \\
        \bottomrule
    \end{tabularx}
\end{table*}

\section{\modelname{} model}
\label{sec:model}
\subsection{Architecture}

\modelname{} combines the Qwen3.5-4B~\cite{qwen3.5} VLM with a flow-matching diffusion transformer (DiT) action expert.
The VLM takes as input the current multi-view observations $\{I_t^{(1)}, \dots, I_t^{(V)}\}$ together with a language instruction $\ell$ and proprioceptive information $q_t$.
The right panel of \cref{fig:arch} illustrates the overall architecture of \modelname{}.

\subsection{Training objectives}
During pretraining, \modelname{} is optimized with two complementary objectives.
The action expert learns executable robot actions through flow matching, while the VLM learns to predict discrete latent actions generated by the frozen MVP-LAM v2.
This joint objective allows the model to learn from both action-labeled robot trajectories and videos without action labels.
We provide the pretraining protocol and implementation details of \modelname{} in \cref{sec:impl_detail}.

\paragraph{Robot action prediction.}
We represent robot actions in a unified action space that includes delta end-effector poses and absolute joint positions.
The model predicts action chunks over a horizon of $H=16$ steps, from $a_t$ to $a_{t+H-1}$.
To accommodate different embodiments within a single action space, the action dimensions of each embodiment are assigned to embodiment-specific slots in a shared $D$-dimensional action vector, with all remaining dimensions zero-padded.
We use $D=60$ for \modelname{}, and a binary mask $M\in\{0,1\}^{H\times D}$ indicates the valid action dimensions for each training sample.
Robot states are represented analogously using a shared 66-dimensional state vector.

Let $A_t\in\mathbb{R}^{H\times D}$ denote the ground-truth action chunk and $\varepsilon\sim\mathcal{N}(0,I)$ denote Gaussian noise.
For a flow-matching time step $\tau\in[0,1]$, we construct the interpolated action and its target velocity as
\begin{equation*}
    A_t^{\tau} = \tau A_t +  (1-\tau)\varepsilon , \qquad u = A_t-\varepsilon.
\end{equation*}
The action expert $v_\psi$ is trained using a masked mean-squared error, normalized by the number of valid action dimensions:
\begin{equation*}
    \mathcal{L}_{\mathrm{FM}}(\omega, \psi)\!
    =\!
    \mathbb{E}\!
    \left[
    \frac{
        \left\|
        M \odot
        \left(
        v_\psi(A_t^{\tau},\tau \mid \Phi_{t, \omega})
        -(A_t-\varepsilon)
        \right)
        \right\|_2^2
    }{
        \|M\|_1
    }
    \right],
\end{equation*}
where $\Phi_{t, \omega}$ is the hidden feature containing $\left\{I_t^{(1)},\dots,I_t^{(V)}, \ell, q_t \right\}$ from the VLM $p_\omega$.
Here, $\odot$ denotes element-wise multiplication, and $\|M\|_1$ is the number of valid action elements.
At inference time, we initialize
$A^0_t\sim\mathcal{N}(0,I)$
and solve the learned flow using four Euler steps:
\begin{equation*}
    A_t^{\tau+\Delta\tau}
    =
    A_t^\tau
    +
    \Delta\tau\,
    v_\psi(A_t^\tau,\tau\mid \Phi_{t,\omega}),
\end{equation*}
where $\Delta \tau$ denotes the Euler integration step size.

\paragraph{Latent action prediction.}
For each video sample, the frozen MVP-LAM v2 encodes observations $(o_t^{(v)},o_{t+1}^{(v)})$ into $N=4$ discrete latent actions
\begin{equation*}
    z=(z_1,\dots,z_N),
    \qquad
    z_j\in\{0,\dots,K-1\},
\end{equation*}
where the codebook size is $K=16$.
We introduce $K$ additional latent action tokens $\langle\texttt{latent\_action}_i\rangle$ to the VLM vocabulary and train the VLM $p_\omega$ to autoregressively predict the latent action sequence as follow:
\begin{equation*}
    \mathcal{L}_{\mathrm{LA}}(\omega)
    =
    -\frac{1}{N}
    \sum_{j=1}^{N}
    \log
    p_\omega
    \left(
    z_j
    \mid
    I_t^{(1)},\dots, I_t^{(V)},\ell, q_t,z_{<j}
    \right).
\end{equation*}
The overall training objective is
\begin{equation*}
    \mathcal{L}_{\mathrm{\modelname{}}}(\omega, \psi)
    =
    \mathcal{L}_{\mathrm{FM}}(\omega, \psi)
    +
    \mathcal{L}_{\mathrm{LA}}(\omega).
\end{equation*}
We apply $\mathcal{L}_\mathrm{LA}$ to all video samples and $\mathcal{L}_\mathrm{FM}$ to robot samples with action labels.

\begin{figure}[!b]
    \centering
    \includegraphics[width=\linewidth]{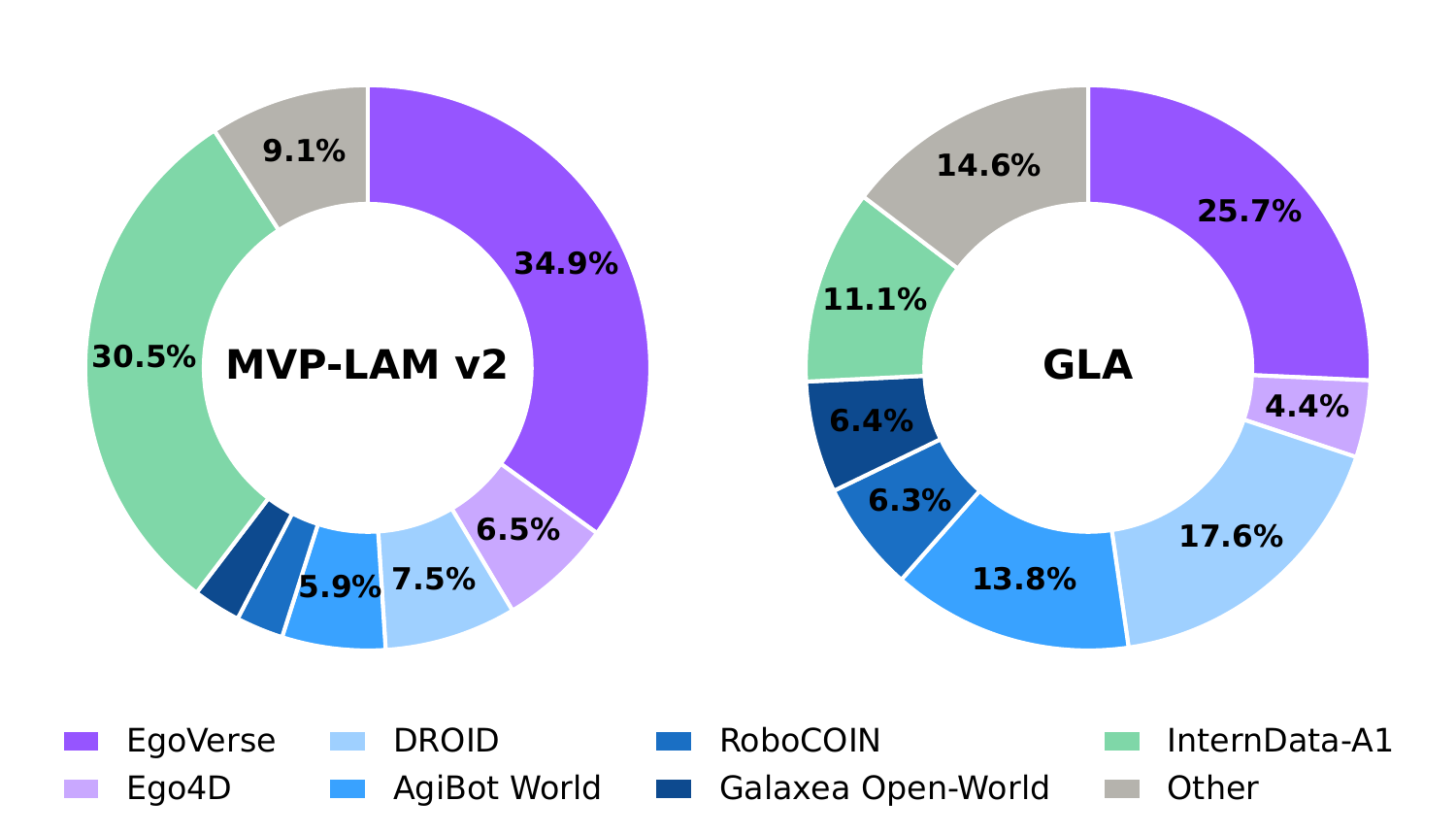}
    \caption{
        \textbf{Training dataset composition for MVP-LAM v2 and \modelname{}.}
        The shares of samples drawn to train MVP-LAM v2 (left) and \modelname{} (right), grouped by dataset. 
    }
    \label{fig:dataset}
\end{figure}

\subsection{Pretraining data and standardization protocol}\label{sec:prepare}

We train MVP-LAM v2 and \modelname{} on a total of 14.1k hours of heterogeneous robot and human video data, roughly 10$\times$ the 312k trajectories used for train to MVP-LAM.
For robot datasets, we standardize state and action representations across embodiments using embodiment-specific URDFs and kinematic models.
We construct both delta end-effector pose and joint-position representations, which are mapped to the shared state and action spaces described above.
This enables trajectories collected from different robot embodiments to be used within a unified training pipeline.
We visualize the pretraining data mixtures of MVP-LAM v2 and \modelname{} in \cref{fig:dataset}.
The complete list of datasets and their sampling weights is provided in \cref{tab:data_mixture}.

Since robot datasets often have limited language diversity, with annotations missing for some demonstrations, we generate new language annotations for robot demonstrations using Qwen3.8-27B~\cite{qwen38}.
Specifically, following the language relabeling strategy of MolmoAct2~\cite{molmoact2}, we first generate detailed descriptions of the atomic actions observed in sampled video frames (e.g., ``Move down to grasp the teddy bear inside the pot, lift it out, and move it to the right'').
We then generate imperative instructions from these descriptions using a predefined set of human instruction styles (e.g., ``Get the teddy bear out of the pot'').
We use the resulting instructions for \modelname{} pretraining.

\section{Experiments}
\label{sec:experiments}

\subsection{Baselines}

We compare \modelname{} against two groups of prior methods: latent-action-based VLAs and generalist VLAs.
The latent-action-based baselines include MVP-LAM~\cite{mvp_lam} and UniVLA~\cite{univla}.
The generalist VLA baselines include the $\pi_0$ family ($\pi_0$ and $\pi_{0.5}$)~\cite{pi0, pi0.5}, the GR00T-N1 family (GR00T-N1.6 and GR00T-N1.7)~\cite{gr00t}, and MolmoAct2~\cite{molmoact2}.
We report the baseline training protocol in \cref{sec:baseline_detail}.

\begin{figure*}[!t]
    \centering
    \includegraphics[width=\linewidth]{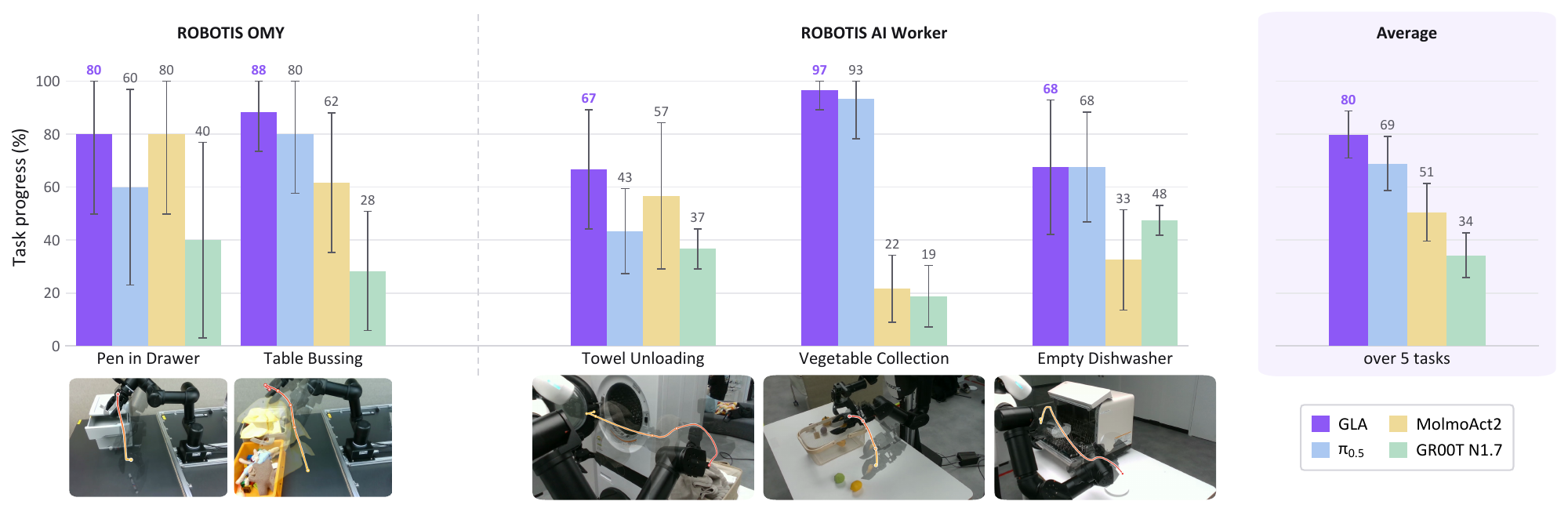}
    \caption{\textbf{Task-specific finetuning performance on real-world manipulation tasks.} Task progress (\%) of \modelname{} and baseline models across five manipulation tasks on OMY and AI Worker.
    Representative task scenes are shown below each plot.
    }
    \label{fig:rw_id}
\end{figure*}

\subsection{Simulation benchmarks}
We evaluate three capabilities that are important for generalist manipulation models.
We provide the evaluation protocol of simulation benchmarks and detailed evaluation results in \cref{sec:sim_detail}.
\begin{enumerate}
    \item \textbf{Task-specific adaptation.} How effectively can a pretrained model adapt to specific tasks through finetuning?
    \item \textbf{Out-of-distribution generalization.} How robust is a task-specific finetuned model to unexpected perturbations?
    \item \textbf{Zero-shot generalization.} How well can a model generalize to diverse tasks without task-specific finetuning?
\end{enumerate}

For task-specific adaptation, we evaluate models on LIBERO~\cite{libero} and RoboCasa-GR1 Tabletop~\cite{gr00t} after finetuning on the corresponding task-specific training data.
For OOD generalization, we perform finetuning of \modelname{} on the standard LIBERO training set and directly evaluate the resulting checkpoint on LIBERO-Plus~\cite{libero_plus} and LIBERO-Para~\cite{libero_para}, without any benchmark-specific finetuning.
These benchmarks measure robustness to changes in the evaluation distribution, including visual, spatial, and language variations.
Finally, we use RoboLab-120~\cite{robolab} and MolmoSpaces~\cite{molmospaces} to evaluate zero-shot generalization without task-specific finetuning on the target benchmark.

We summarize the results in \cref{tab:simulation_results}.
\modelname{} outperforms all baselines in task-specific adaptation, OOD generalization, and zero-shot generalization.
For task-specific adaptation, \modelname{} achieves success rates of 99.2\% on LIBERO and 60.8\% on RoboCasa-GR1 Tabletop.
Notably, the embodiment of RoboCasa-GR1 is not included in our pretraining dataset, demonstrating that \modelname{} can effectively adapt to a previously unseen robot embodiment through task-specific finetuning.

For OOD generalization, \modelname{} achieves 92.9\% on LIBERO-Plus and 85.0\% on LIBERO-Para.
In particular, the substantial improvement on LIBERO-Plus demonstrates the robustness of \modelname{} to visual and spatial distribution shifts beyond the standard training distribution.
Finally, \modelname{} achieves success rates of 29.2\% on RoboLab-120 and 43.1\% on MolmoSpaces \emph{without} benchmark-specific finetuning.
These results demonstrate that \modelname{} provides strong task-specific adaptation and generalization even without additional training on target tasks.

\begin{figure}[!b]
    \centering
    \includegraphics[width=\linewidth]{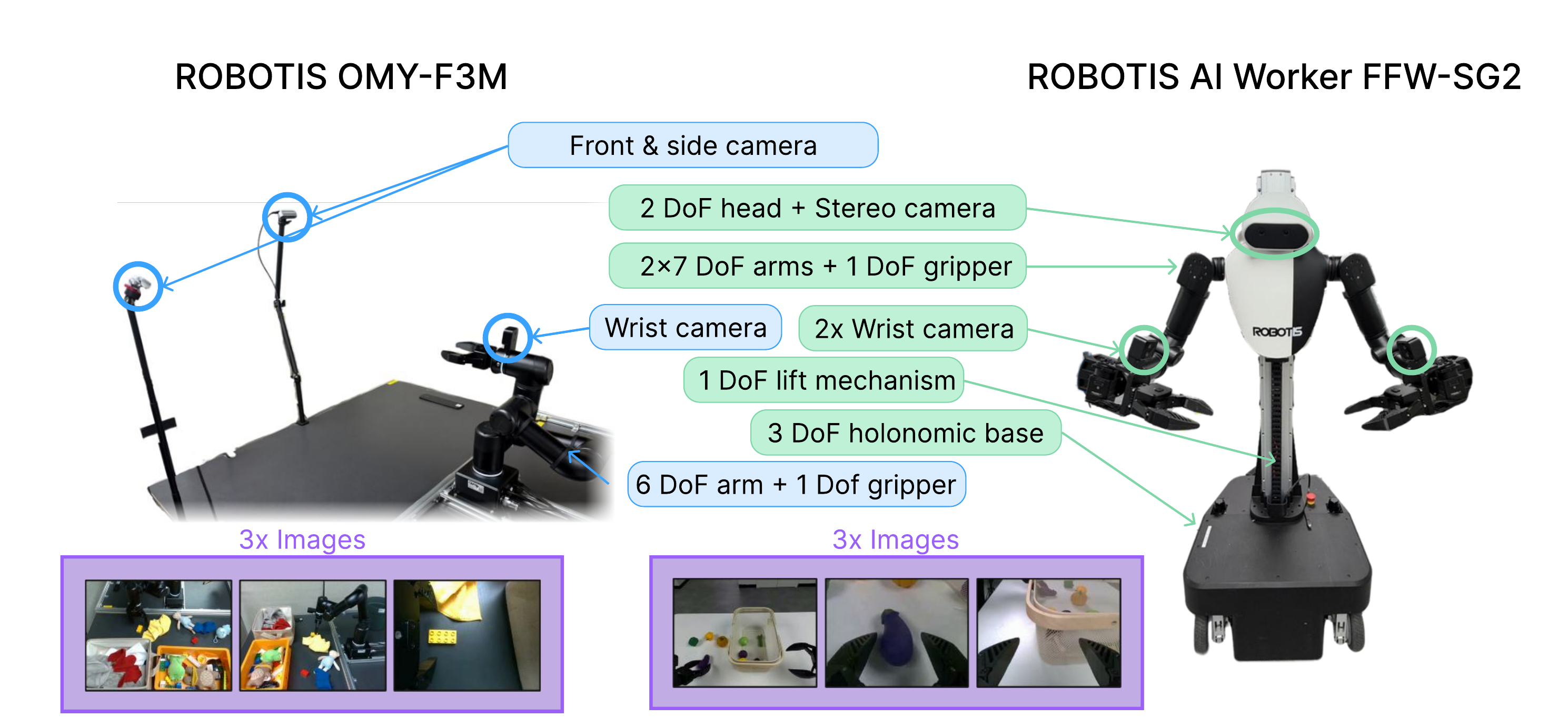}
    \caption{\textbf{Robot system overview.}
    We use a single-arm OMY and a bimanual AI Worker.
    On both platforms, we use three camera views for every real-world robot evaluation. 
    }
    \label{fig:rw_platforms}
\end{figure}

\subsection{Real-world benchmark}
We further evaluate \modelname{} on real-world manipulation tasks.
As in the simulation benchmarks, we consider three evaluation settings: task-specific finetuning, out-of-distribution generalization, and zero-shot generalization.
We report task progress, which measures partial task completion with 95\% confidence intervals following the method of \citet{stat}.
We use two robot platforms for real-world experiments: the single-arm ROBOTIS OMY and the bimanual AI Worker, as shown in \cref{fig:rw_platforms}.
Neither robot is included in the pretraining dataset of \modelname{}.
We report the detailed evaluation protocol and criteria in \cref{sec:rw_eval}.

\begin{figure*}[!t]
    \centering
    \includegraphics[width=\linewidth]{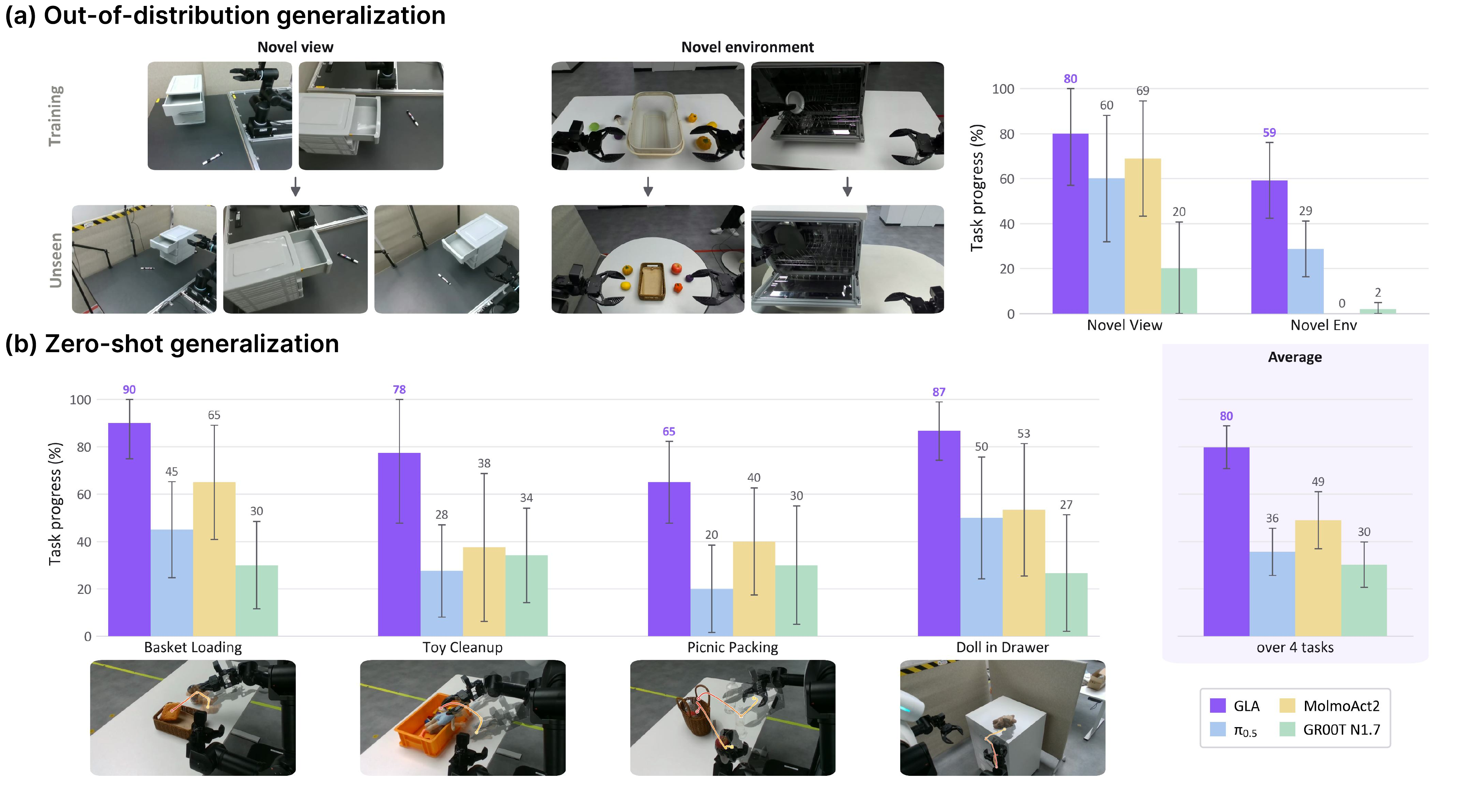}
    \caption{\textbf{Out-of-distribution and zero-shot generalization in real-world manipulation.} (a) OOD evaluation under novel viewpoints and environments, with training and unseen conditions illustrated alongside task progress (\%).
    (b) Zero-shot evaluation on four held-out manipulation tasks without task-specific finetuning.
    \modelname{} achieves the highest average task progress among the baselines in both settings.
    }
    \label{fig:rw_ood_zs}
\end{figure*}

\subsubsection{Task-specific finetuning}\label{sec:eval_task}

We first evaluate whether \modelname{} can be effectively adapted to standard manipulation tasks.
For each task, we collect task-specific demonstrations for finetuning.

\noindent\textbf{\task{1}.}
The robot must pick up a pen, place it inside the drawer, and close the drawer.

\noindent\textbf{\task{2}.}
The robot must organize scattered objects on the table by placing clothes in a basket and toys in a toy box.
This task evaluates the model's ability to grasp diverse objects, including deformable ones, and identify the appropriate destination for each object.

\noindent\textbf{\task{3}.}
The robot must take a towel from the dryer, pass it to its right hand, and place it in a basket.

\noindent\textbf{\task{4}.}
The robot must pick up randomly positioned vegetables and put them into a basket.
This task requires the robot to reliably localize and grasp objects across successive manipulation steps.

\noindent\textbf{\task{5}.}
The robot must open the dishwasher, retrieve a plate through a handover, place it on the table, and close the dishwasher after returning the rack.
This task evaluates the robot's ability to perform precise end-effector control and coordinated bimanual manipulation.

\subsubsection{Out-of-distribution generalization}
As in our simulation experiments, we evaluate whether a task-specific policy remains robust under distribution shifts in the real world.
For OOD evaluations, we directly evaluate the corresponding task-specific finetuned checkpoints without any additional adaptation to the OOD setting.
We consider the following OOD scenarios based on our evaluation tasks in \cref{sec:eval_task}.

\noindent
\textbf{Novel views.}
We evaluate the robustness of \modelname{} to three novel camera viewpoints on T1.
We change one of the front or side cameras to novel viewpoints.

\noindent
\textbf{Novel environment.}
We evaluate environment-level generalization using T4 and T5.
Specifically, we change the objects, table height, and the robot's initial pose, including the head and lift heights, relative to the original setup.

\subsubsection{Zero-shot generalization}
We evaluate the ability of \modelname{} to perform unseen manipulation tasks without task-specific finetuning.
We separately post-train \modelname{} on approximately 300 hours of multi-task data collected using AI Worker and evaluate the resulting checkpoints on held-out tasks without any additional finetuning, measuring task progress.
\emph{No demonstrations of the held-out tasks are included} in the post-training dataset, and the objects and environments used for evaluation are also \emph{unseen during post-training}.
Further details on the zero-shot evaluation protocol and the AI Worker post-training dataset are provided in \cref{sec:rw_eval}.

\noindent\textbf{\task{6}.}
The robot must place the bread and cup in the basket.

\noindent\textbf{\task{7}.}
The robot must place all toys in the toy box.

\noindent\textbf{\task{8}.}
The robot must place the apple and water bottle in the picnic basket.

\noindent\textbf{\task{9}.}
The robot must place the doll in the drawer and close the drawer.

\subsubsection{Results on the real-world benchmark}
\cref{fig:rw_id} presents the task-specific finetuning results across two robot embodiments.
\modelname{} achieves the highest average task progress of 80\%, consistently outperforming the evaluated generalist policies on both embodiments.
Consistent with our simulation results, these results suggest that \modelname{} can effectively adapt to robot embodiments unseen during pretraining using task-specific demonstrations.

\cref{fig:rw_ood_zs} presents the results of OOD and zero-shot evaluations.
In OOD evaluations, \modelname{} achieves 80\% task progress under novel camera viewpoints and 59\% in novel environments, where it outperforms the baselines by a wider margin.
Notably, \modelname{} achieves 80\% average task progress on held-out tasks following multi-task post-training, without any task-specific finetuning.
Together, these results demonstrate that \modelname{} combines strong task-specific adaptation with robustness to environmental changes and generalization to unseen manipulation tasks.
\Cref{fig:rw_rollouts} shows example rollouts for all three real-world evaluation settings.
Additional experimental results and analyses on MVP-LAM v2 and \modelname{} are provided in \cref{sec:extended_experiment}.

\begin{figure}[!t]
    \centering
    \includegraphics[width=\linewidth]{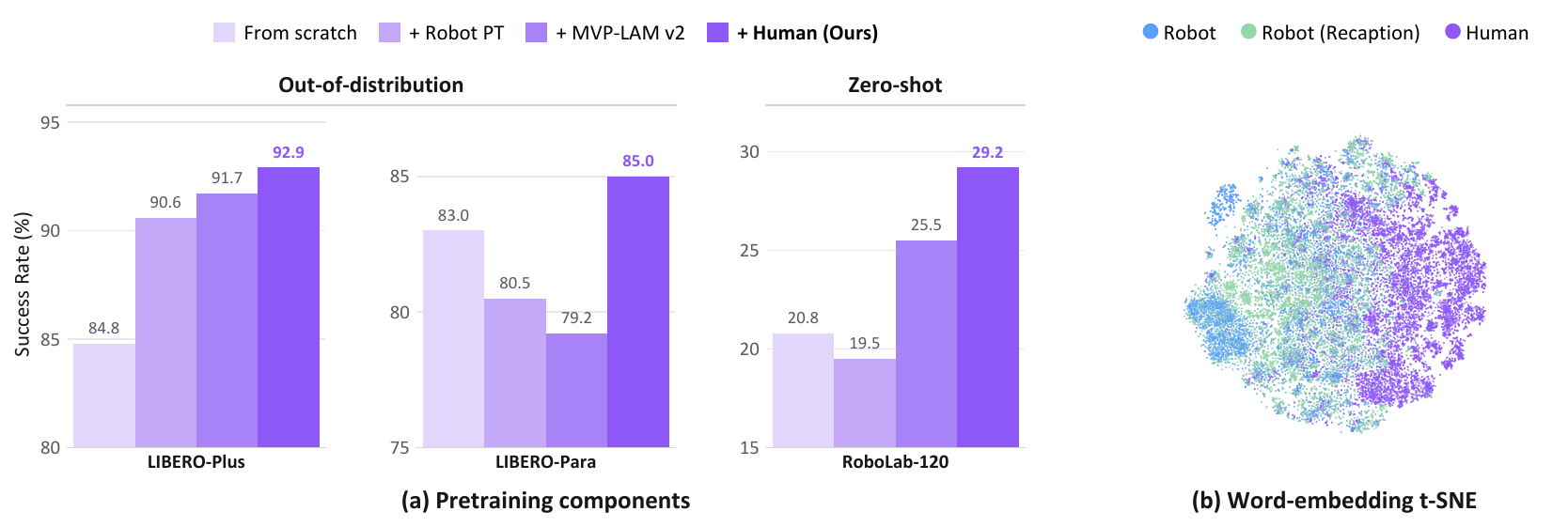}
    \caption{\textbf{Effects of MVP-LAM v2 and large-scale pretraining.}
    (Left) Success rates on LIBERO-Plus, LIBERO-Para, and RoboLab-120 as pretraining components are progressively introduced.
    (Right) t-SNE projection of word embeddings from human data and from robot data before and after recaptioning.}
    \label{fig:ablation}
\end{figure}

\subsection{Ablation studies}\label{sec:additional_exp}

We investigate how each component of our pretraining framework contributes to generalization.
To this end, we progressively introduce robot action pretraining, latent action supervision, and large-scale human video pretraining.
We first consider \modelname{} (from scratch), which is directly finetuned on downstream tasks without pretraining.
We then pretrain the model on robot data using only $\mathcal{L}_\mathrm{FM}$, followed by incorporating latent action supervision $\mathcal{L}_\mathrm{LA}$ from MVP-LAM v2.
Finally, we extend latent action pretraining to large-scale human videos to obtain the full \modelname{}.

As shown in \cref{fig:ablation} (left), latent action supervision from MVP-LAM v2 and large-scale human video pretraining both contribute substantially to the generalization performance of \modelname{} on LIBERO-Plus and RoboLab-120.
Notably, robot-only pretraining using $\mathcal{L}_\mathrm{FM}$ does not improve zero-shot generalization and instead degrades performance compared with GLA (from scratch).
We hypothesize that action-only pretraining on robot datasets with limited diversity weakens the VLM's pretrained vision-language capabilities, leading to degraded zero-shot performance~\cite{vlm2vla, vlact}.
Adding latent action supervision from MVP-LAM v2 during robot pretraining recovers zero-shot generalization performance.
However, neither additional robot data nor latent action supervision improves robustness to variations in language descriptions.

To investigate this difference, we compare the language diversity of human and robot video datasets, including robot annotations before and after applying our recaptioning pipeline.
The t-SNE projections in \cref{fig:ablation} (right) visualize word embeddings from annotations in the robot and human pretraining datasets.
Although the recaptioning pipeline described in \cref{sec:prepare} expands the vocabulary coverage of robot pretraining data, human video annotations still span a broader region of the projected embedding space, including regions sparsely covered by robot annotations.
Together with the ablation results, these observations indicate that large-scale human video pretraining plays a key role in OOD and zero-shot generalization, particularly by expanding the diversity of language supervision beyond what robot datasets alone can provide.

\section{Agentic Control of \modelname{}}
Although \modelname{} acquires diverse manipulation skills through large-scale pretraining and post-training, complex manipulation tasks may benefit from higher-level reasoning and adaptive skill composition.
To investigate this capability, we integrate \modelname{} into an agentic execution framework, where a VLM-based agent orchestrates learned manipulation skills and scripted control primitives.
We build on the agentic execution framework of \citet{harness_vla} and use open-weight VLMs (Qwen 3.8-Flash-Next~\cite{qwen38_next} and DeepSeek V4.1-Flash~\cite{deeoseek_4_1}) as the high-level agent to evaluate task success on LIBERO-Pro~\cite{libero_pro}.

\begin{figure*}
    \centering
    \includegraphics[width=\linewidth]{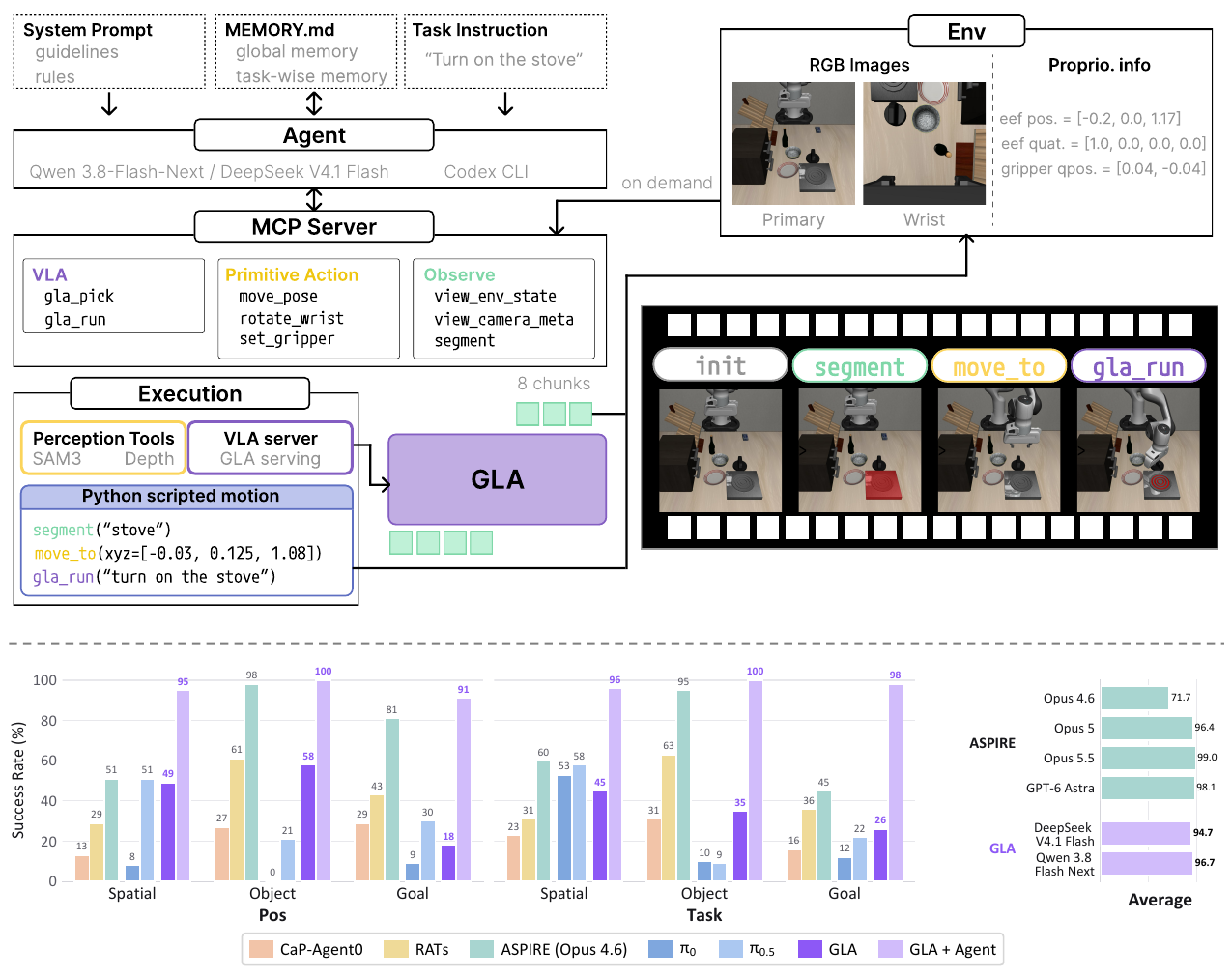}
    \caption{\textbf{Agentic control of \modelname{} on LIBERO-Pro.} (Top) Overview of the agentic execution framework, where a VLM-based agent orchestrates \modelname{}, scripted control primitives, and perception tools. A representative execution sequence is shown on the right. (Bottom left) Success rates (\%) across Spatial, Object, and Goal tasks under Position and Task variations. (Bottom right) Average success rates of agentic \modelname{} and ASPIRE using different high-level agent models.}
    \label{fig:agent_res}
\end{figure*}

Before evaluation, the agent explores each task with \modelname{} on a development seed, recording successful strategies and observed failures.
These records are summarized into execution guidelines incorporated into the agent's system prompt.
During evaluation, the agent uses the collected memory without further updates and the agent selects between running the VLA and executing scripted control primitives based on visual observations and robot state at each decision step.
After each physical tool call, the agent receives RGB observations along with robot proprioception, while depth information is accessed through 3D localization tools.
The overall execution pipeline and a representative manipulation sequence are illustrated in \cref{fig:agent_res} (top).

We compare agentic \modelname{} against agent-based methods (CaP-Agent0~\cite{cap_x}, RATs~\cite{rats}, and ASPIRE~\cite{aspire}) and standalone VLA policies ($\pi_0$, $\pi_{0.5}$, and \modelname{}) on LIBERO-Pro.
As shown in \cref{fig:agent_res} (bottom left), agentic \modelname{} achieves the highest success rate in five of the six evaluation settings.
Using the open-weight VLM model as its high-level agent, \modelname{} achieves an average success rate of 95\%, outperforming ASPIRE with Claude Opus 4.6 and approaching its performance with other proprietary frontier models, as shown in \cref{fig:agent_res} (bottom right).
These results demonstrate that \modelname{} achieves strong manipulation performance when integrated with a high-level agent, even without relying on proprietary reasoning models.
\section{Conclusions and future work}
\subsection{Conclusion}
We introduced GLA, a generalist vision-language-action model pretrained on approximately 14.1k hours of heterogeneous human and robot videos by jointly learning latent actions and continuous robot actions.
To provide latent action supervision, we developed MVP-LAM v2, an extension of MVP-LAM that learns task-relevant and view-consistent latent actions and supports integration with generalist VLA architectures.
We evaluated GLA against existing generalist manipulation policies in simulation and real-world environments across three key capabilities: task-specific adaptation, out-of-distribution robustness, and zero-shot task generalization.
Our experiments demonstrate that GLA achieves strong performance across all three settings.
Our ablation studies show that both MVP-LAM v2 latent action supervision and heterogeneous video pretraining are important for out-of-distribution robustness and zero-shot generalization.
We further demonstrate that GLA achieves strong performance when integrated into an agentic execution framework, outperforming existing agent-based manipulation methods on LIBERO-Pro.
Together, these results demonstrate the effectiveness of latent action supervision for leveraging heterogeneous videos to improve generalization in robot manipulation.

\subsection{Future work}
We acknowledge limitations of GLA that motivate future research.
First, although GLA demonstrates strong generalization across diverse manipulation scenarios, its performance depends heavily on the quality of latent actions.
If the learned latent actions fail to preserve action-related information, extending VLA training alone may not improve performance.
Second, despite increasing the diversity of language annotations compared to the original robot datasets, GLA still struggles with instructions in languages not covered during VLA training, such as non-English languages.
Improving latent action supervision and expanding language coverage through pretraining data and the recaptioning pipeline are important directions for future work.
We hope this framework provides a foundation for developing more general-purpose embodied intelligence beyond manipulation.

{
    \small
    \bibliographystyle{ieeenat_fullname}
    \bibliography{main}
}

\clearpage
\setcounter{page}{1}
\maketitlesupplementary
\appendix
\section{Results on simulation benchmarks}\label{sec:sim_detail}
We present the detailed results on LIBERO, LIBERO-Plus, and MolmoSpaces in \cref{tab:libero_details,tab:libero_plus_details,tab:molmospaces_details}, respectively.

\subsection{Task-specific adaptation}\label{sec:sim_task_specific}
We follow the StarVLA finetuning and closed-loop evaluation protocol for task-specific adaptation \citep{starvla}. Our pretrained variants share the same training configuration within each benchmark, and baselines follow their official recipes.

\paragraph{LIBERO.}
We jointly train on the four suites for 30k steps with a global batch size of 32.
We evaluate 20 episodes per task for Spatial, Object, and Goal and 50 episodes per task for Long, with a maximum of 720 steps per episode.
\modelname{} achieves consistently high success rates across all four LIBERO suites.

\begin{table}[!h]
    \centering
    \caption{\textbf{Detailed results on LIBERO.} Bold and underline denote the best and second-best results, respectively. $\dagger$ denotes the results reported in previous work.}
    \label{tab:libero_details}
    \footnotesize
    \setlength{\tabcolsep}{2.7pt}
    \begin{tabularx}{\linewidth}{@{}lYYYYY@{}}
        \toprule
        Method & Spatial & Object & Goal & Long & \textbf{Avg.} \\ \midrule
        \rowcolor{glarow}
        \textbf{\modelname{}} & \textbf{99.4} & \textbf{100.0} & \textbf{98.6} & \textbf{98.8} & \textbf{99.2} \\
        $\pi_0\dagger$ & 96.8 & 98.8 & 95.8 & 85.2& 94.2\\
        $\pi_{0.5}\dagger$ & \underline{98.8} & 98.2 & 98.0 & 92.4 & 96.9 \\
        GR00T-N1.6$\dagger$ & 96.0 & \textbf{100.0} & 98.0 & \underline{97.5} & \underline{97.9} \\
        GR00T-N1.7$\dagger$ & 97.7 & 97.5 & \underline{98.5} & 94.4 & 97.0\\
        \bottomrule
    \end{tabularx}
\end{table}

\paragraph{RoboCasa-GR1.}
We run finetuning for 25k steps with a global batch size of 128, using 1{,}000 demonstrations per task across 24 tasks.
The model predicts 29-dimensional absolute joint actions from egocentric images without proprioceptive input.
We evaluate 200 episodes per task with a maximum of 720 control steps per episode.

\begin{table}[!t]
\centering
\caption{
\textbf{Success rates (\%) on RoboCasa-GR1 Tabletop Tasks.}
Best and second-best results are shown in
\textbf{bold} and \underline{underline}, respectively.
$\dagger$ denotes the results reported in previous work.
}
\label{tab:robocasa_gr1_detailed}
\setlength{\tabcolsep}{2pt}
\renewcommand{\arraystretch}{1.08}
\scriptsize
\resizebox{\columnwidth}{!}{%
\begin{NiceTabular}{lc>{\hspace{3pt}}ccccc}
\CodeBefore
  \columncolor{glarow}{2}
\Body
\toprule
Task
& {\textbf{\modelname{}}}
& $\pi_0$
& $\pi_{0.5}$
& MolmoAct2
& GR00T-N1.6$\dagger$
& GR00T-N1.7$\dagger$ \\
\midrule
\emph{Close (6 tasks)} & & & & & & \\
Bottle to Cabinet & \textbf{88.0} & 22.5 & 50.5 & 45.5 & 51.5 & \underline{70.0} \\
Can to Drawer & \textbf{72.0} & 45.0 & 59.5 & 55.0 & 13.0 & \underline{70.0} \\
Cup to Drawer & \textbf{48.0} & 20.5 & 26.5 & 29.5 & 8.5 & \underline{35.0} \\
Milk to Microwave & \textbf{76.0} & 27.0 & 38.0 & 37.5 & 14.0 & \underline{45.0} \\
Potato to Microwave & \textbf{48.0} & 26.0 & 28.5 & 32.5 & \underline{41.5} & 40.0 \\
Wine to Cabinet & \textbf{72.0} & 20.5 & 31.5 & 41.0 & 16.5 & \underline{65.0} \\
\cmidrule{1-7}
Close Average & \textbf{67.3} & 26.9 & 39.1 & 40.2 & 24.2 & \underline{54.2} \\
\midrule
\emph{Novel (18 tasks)} & & & & & & \\
Cuttingboard to Basket & \textbf{58.0} & \underline{36.0} & 29.5 & 29.0 & \textbf{58.0} & 10.0 \\
Cuttingboard to Cardboardbox & \textbf{52.0} & 21.0 & 25.5 & 31.0 & \underline{46.5} & 30.0 \\
Cuttingboard to Pan & \textbf{76.0} & 28.0 & 39.0 & 40.0 & \underline{68.5} & 40.0 \\
Cuttingboard to Pot & \textbf{72.0} & 29.5 & 35.5 & 36.0 & \underline{65.0} & 45.0 \\
Cuttingboard to Tieredbasket & \textbf{56.0} & 14.0 & 21.5 & 25.5 & \underline{46.5} & 25.0 \\
Placemat to Basket & \underline{52.0} & 18.5 & 23.0 & 32.5 & \textbf{58.5} & 40.0 \\
Placemat to Bowl & \textbf{60.0} & 12.0 & 24.5 & 35.0 & \underline{57.5} & 40.0 \\
Placemat to Plate & \textbf{68.0} & 16.0 & 35.0 & 37.5 & \underline{63.0} & 40.0 \\
Placemat to Tieredshelf & \textbf{30.0} & 11.5 & 10.5 & 12.0 & \underline{28.5} & 18.2 \\
Plate to Bowl & \textbf{58.0} & 13.5 & 28.0 & 34.5 & \underline{57.0} & 50.0 \\
Plate to Cardboardbox & \textbf{56.0} & 13.5 & 27.5 & 33.5 & \underline{43.5} & 35.0 \\
Plate to Pan & \textbf{64.0} & 14.5 & 27.0 & 29.0 & \underline{51.0} & 40.0 \\
Plate to Plate & 74.0 & 27.5 & 38.0 & 52.0 & \textbf{78.7} & \underline{75.0} \\
Tray to Cardboardbox & \textbf{64.0} & 25.0 & 35.0 & 38.0 & 51.5 & \underline{60.0} \\
Tray to Plate & \underline{64.0} & 24.0 & 39.0 & 51.5 & \textbf{71.0} & 50.0 \\
Tray to Pot & \textbf{70.0} & 31.0 & 33.5 & 36.5 & \underline{64.5} & 45.0 \\
Tray to Tieredbasket & 40.0 & 20.5 & 22.0 & 31.0 & \textbf{57.0} & \underline{55.0} \\
Tray to Tieredshelf & \underline{40.0} & 5.5 & 14.5 & 23.5 & 31.5 & \textbf{45.0} \\
\cmidrule{1-7}
Novel Average & \textbf{58.6} & 20.1 & 28.2 & 33.8 & \underline{55.4} & 41.3 \\
\midrule
Overall Average & \textbf{60.8} & 21.8 & 31.0 & 35.4 & \underline{47.6} & 44.5 \\
\bottomrule
\end{NiceTabular}%
}
\end{table}

\subsection{Out-of-distribution generalization}\label{sec:sim_ood}
We evaluate the same LIBERO checkpoint on LIBERO-Plus and LIBERO-Para without further training.
LIBERO-Plus evaluates seven perturbation factors across 10{,}002 episodes.
LIBERO-Para evaluates 4{,}092 paraphrased instructions from LIBERO-Goal, with a maximum of 300 steps per episode.

On LIBERO-Plus, \modelname{} achieves the highest success rates across all seven perturbation categories, outperforming the strongest baseline, MolmoAct2, by 4.4 percentage points on average.
Notably, under camera perturbations, \modelname{} also achieves 83.7\%, surpassing $\pi_{0.5}$, the best-performing baseline in this category, by 7.7 percentage points.

\begin{table}[!h]
    \centering
    \caption{\textbf{Detailed results on LIBERO-Plus.} BG and Lang.\ denote the background and language perturbations. Bold and underline denote the best and second-best results, respectively. $\dagger$ denotes the results reported in previous work.}
    \label{tab:libero_plus_details}
    \footnotesize
    \setlength{\tabcolsep}{2.7pt}
    \begin{tabular}{@{}lcccccccc@{}}
        \toprule
        Method & BG & Camera & Lang. & Layout & Light & Noise & Robot & \textbf{Avg.} \\ \midrule
        \rowcolor{glarow}
        \textbf{\modelname{}} & \textbf{98.7}  & \textbf{83.7} & \textbf{92.1}  & \textbf{88.7}   & \textbf{99.1} & \textbf{94.4}  & \textbf{97.0} & \textbf{92.9} \\
        $\pi_0\dagger$ & 81.4 & 13.8 & 58.8 & 68.8 & 85.0 & 79.0 & 6.0 & 53.6 \\
        $\pi_{0.5}\dagger$ &  95.9 & \underline{76.0} &  85.8 & \underline{86.6} & 96.9 &  \underline{88.9} & 75.9 & 85.7 \\
        GR00T-N1.6 & 88.9 & 35.2 & 79.4 & 70.3 & 88.4 & 52.3 & 51.4 & 64.3 \\
        GR00T-N1.7  & 92.7 &  56.8 & 80.8 & 74.4 & 92.3 & 70.6 & 74.1 & 75.9\\
        MolmoAct2 & \underline{97.6} & 75.3 & \underline{89.9} & 86.1 & \underline{97.4} & 84.9 & \underline{94.3} & \underline{88.5} \\
        \bottomrule
    \end{tabular}
\end{table}

\subsection{Zero-shot generalization}\label{sec:sim_zero_shot}
We evaluate \modelname{} on RoboLab-120 and MolmoSpaces without benchmark-specific finetuning.

\noindent
\textbf{RoboLab-120.}
RoboLab-120~\cite{robolab} covers 120 manipulation tasks that assess visual, relational, and procedural competencies.
\modelname{} achieves a success rate of 29.2\%, compared with 28.0\% for the strongest baseline, $\pi_{0.5}$ (\cref{tab:robolab_details}).

\begin{table}[!h]
    \centering
    \caption{\textbf{Detailed results on RoboLab-120.} Bold and underline denote the best and second-best results, respectively. $\dagger$ denotes the results reported in previous work.
    }
    \label{tab:robolab_details}
    \footnotesize
    \setlength{\tabcolsep}{2.7pt}
    \begin{tabularx}{\linewidth}{@{}lYcYYY@{}}
        \toprule
        Method & Simple & Moderate & Complex & \textbf{Avg.} \\ \midrule
        \rowcolor{glarow}
        \textbf{\modelname{}} & \textbf{31.9} & \underline{28.5} & \textbf{21.2} & \textbf{29.2} \\
        $\pi_0$$\dagger$ & 7.2 & 3.6 & 0.0 & 5.0  \\
        $\pi_{0.5}$$\dagger$ & \underline{29.7} & \textbf{31.5} & \underline{13.5} & \underline{28.0} \\
        GR00T-N1.6 & 8.8 & 7.9 & 0.0 & 7.2 \\
        GR00T-N1.7$\dagger$ & 11.4 & 7.7 & 0.0 & 8.6 \\
        MolmoAct2 & 13.4 & 13.6 & 2.4 & 11.9 \\
        UniVLA & 0.5 & 2.1 & 0.0 & 0.9 \\
        \bottomrule
    \end{tabularx}
\end{table}

\noindent
\textbf{MolmoSpaces.}
We report success rates for four task categories in MolmoSpaces~\cite{molmospaces}: Pick, Pick \& Place, Open, and Close.
We give each category equal weight in the average.
\modelname{} achieves the highest average success rate of 43.1\%, with the highest category scores on Pick (58.8\%) and Pick \& Place (35.7\%) (\cref{tab:molmospaces_details}).

\begin{table}[!h]
    \centering
    \caption{\textbf{Detailed results on MolmoSpaces.} Bold and underline denote the best and second-best results, respectively. $\dagger$ denotes the results reported in previous work.}
    \label{tab:molmospaces_details}
    \footnotesize
    \setlength{\tabcolsep}{2.7pt}
    \begin{tabularx}{\linewidth}{@{}lYcYYY@{}}
        \toprule
        Method & Pick & Pick \& Place & Open & Close & \textbf{Avg.} \\ \midrule
        \rowcolor{glarow}
        \textbf{\modelname{}} & \textbf{58.8} & \textbf{35.7} & \underline{19.4} & {58.7} & \textbf{43.1} \\
        $\pi_0$ & 14.9 & 14.1 & 11.7 & 54.9 & 23.9 \\
        $\pi_{0.5}$ & 31.6 & 16.5 & \textbf{21.3} & 67.1 & 34.1 \\
        GR00T-N1.6 & 36.4 & 11.9 & 6.4 & 52.8 & 26.9 \\
        GR00T-N1.7 & 23.0 & 11.1 & 9.0 & \textbf{77.5} & 30.1 \\
        MolmoAct2$\dagger$ & \underline{43.7} & \underline{26.7} & 9.5 & \underline{70.8} & \underline{37.7}\\
        UniVLA & 5.2 & 0.4 & 5.0 & 36.3 & 11.7 \\
        MVP-LAM & 5.7 & 0.2 & 2.4 & 36.7 & 11.3 \\
        \bottomrule
    \end{tabularx}
\end{table}

\section{Implementation Details}\label{sec:impl_detail}

\subsection{Unified Action Space.}

\begin{figure}[!h]
    \centering
    \includegraphics[width=\linewidth]{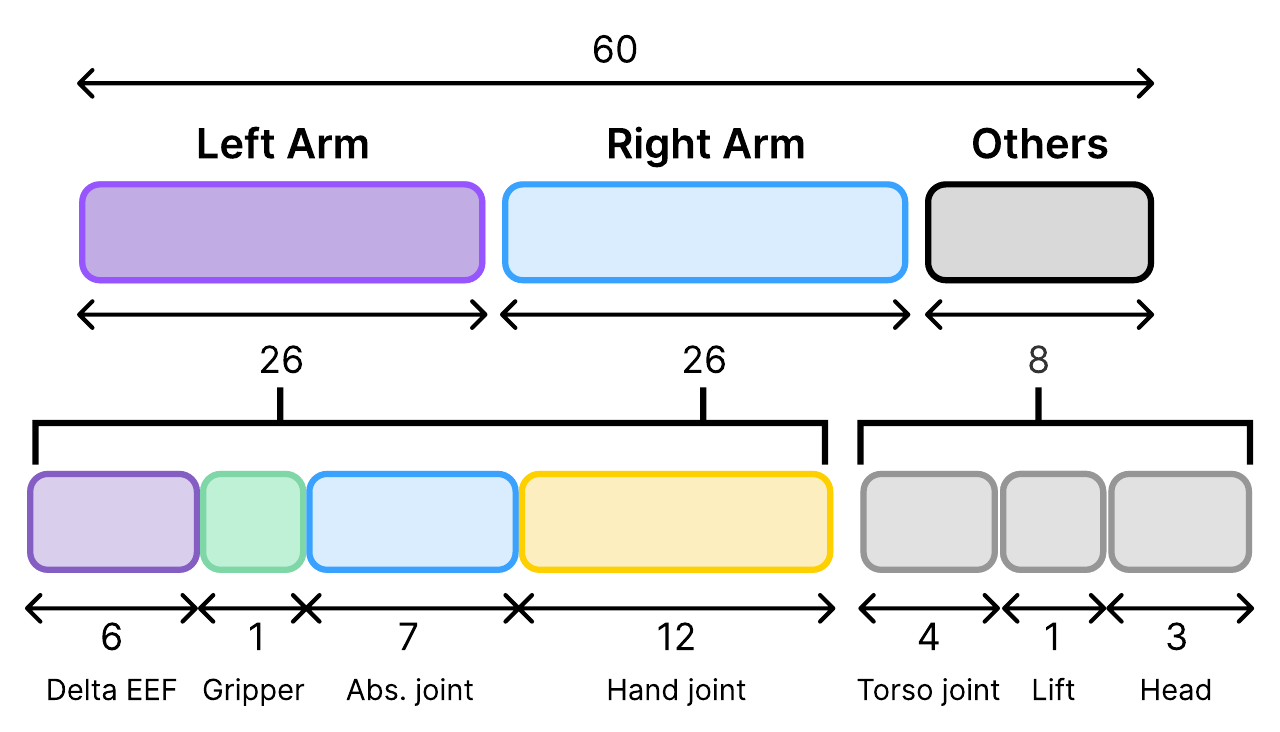}
    \caption{\textbf{Details of the unified action space of \boldmodelname{}.}    The 60-dimensional action space consists of 26 dimensions for each arm and 8 dimensions for other robot components.}
    \label{fig:unified_action}
\end{figure}

As illustrated in \cref{fig:unified_action}, we define a 60-dimensional unified action space to accommodate diverse robot embodiments with different action representations.
The action space allocates 26 dimensions to each arm and 8 dimensions to other robot components.
For each arm, the action dimensions consist of a 6-dimensional delta end-effector pose, a 1-dimensional gripper command, 7 absolute joint positions, and 12 hand joint positions.
The remaining 8 dimensions represent 4 torso joints, 1 lift joint, and 3 head joints.
Each embodiment uses the relevant action dimensions, allowing \modelname{} to support diverse robot configurations within a unified action space.

\begin{table}[!h]
\centering
\caption{\textbf{Pretraining data mixture.} Percentages denote the fraction of samples drawn from each dataset. EgoVerse contains both human and robot episodes; its human videos account for 33.72\% and 22.87\% of all samples for MVP-LAM v2 and \modelname{}, respectively. Values may not sum exactly due to rounding.}
\label{tab:data_mixture}
\footnotesize
\setlength{\tabcolsep}{3pt}
\begin{tabular}{@{}llrrr@{}}
\toprule
 & & & \multicolumn{2}{c}{Share (\%)} \\
\cmidrule(l){4-5}
Dataset & Type & Hours & MVP-LAM v2 & \modelname{} \\
\midrule
EgoVerse~\cite{egoverse} & Both & 4,542.3 & 34.94 & 25.71 \\
InternData-A1~\cite{interndata_a1} & Sim & 3,279.4 & 30.51 & 11.13 \\
DROID~\cite{droid} & Real & 511.7 & 7.55 & 17.60 \\
Ego4D~\cite{ego4d} & Human & 216.6 & 6.50 & 4.41 \\
AgiBot World~\cite{agibot_world} & Real & 2,732.0 & 5.92 & 13.79 \\
Galaxea Open-World~\cite{galaxea} & Real & 541.1 & 2.74 & 6.39 \\
RoboCOIN~\cite{robocoin} & Real & 705.1 & 2.71 & 6.33 \\
EgoDex~\cite{egodex} & Human & 724.8 & 1.84 & 1.25 \\
BridgeData V2~\cite{bridgedata_v2} & Real & 105.2 & 1.71 & 4.00 \\
Sth-Sth V2~\cite{sthsth_v2} & Human & 26.0 & 1.56 & 1.06 \\
RH20T~\cite{rh20t} & Real & 97.7 & 1.46 & 3.41 \\
RT-1~\cite{rt1} & Real & 350.6 & 0.74 & 1.73 \\
RDT-1B~\cite{rdt1b} & Real & 35.6 & 0.57 & 1.34 \\
BC-Z~\cite{bc_z} & Real & 152.0 & 0.45 & 1.05 \\
EPIC-KITCHENS~\cite{epic_kitchens} & Human & 15.7 & 0.33 & 0.23 \\
Ego-Exo4D~\cite{ego_exo4d} & Human & 15.9 & 0.28 & 0.19 \\
RoboSet~\cite{roboset} & Real & 78.9 & 0.17 & 0.40 \\
\midrule
Human total & & -- & 44.24 & 30.00 \\
Robot total & & -- & 55.76 & 70.00 \\
Total & & 14,130.8 & 100 & 100 \\
\bottomrule
\end{tabular}
\end{table}

\subsection{Training Protocols}\label{sec:baseline_detail}

\paragraph{Training mixture.}
\cref{tab:data_mixture} reports the sampling weights of the pretraining datasets used for MVP-LAM v2 and \modelname{}.
For MVP-LAM v2, we determine the sampling weights based on task diversity, robot embodiments, and the number of available viewpoints.
For \modelname{}, we use the same sampling strategy but cap human video and simulation data, as our primary focus is real-world robot manipulation.

\paragraph{GLA Pretraining.}\label{sec:gla_training}
We train \modelname{} for 100k optimization steps on 64 NVIDIA B200 GPUs.
We use a per-GPU batch size of 24, resulting in a global batch size of 1,536.
We optimize the model using AdamW with $\beta_1=0.9$, $\beta_2=0.95$, and a weight decay of $1e-8$.
The learning rate is set to $1e-5$ for the VLM and $1.22e-4$ for the action expert and layer projectors.
The learning rates are linearly warmed up for the first 5k steps and kept constant thereafter.

\paragraph{Real-World Baseline Training.}
We follow the official finetuning recipes of each baseline, preserving their optimizer, action representation, and trainable parameter settings.

\noindent\textit{Task-specific finetuning.}
For $\pi_{0.5}$, we follow the official ALOHA finetuning configuration in openpi~\cite{pi0.5} and train for 35 epochs.
GR00T-N1.7 follows its official LIBERO recipe with 126 epochs, while MolmoAct2 follows the LeRobot finetuning guide with 50k steps.
We use full finetuning for $\pi_{0.5}$, freeze the VLM for GR00T-N1.7, and apply LoRA with rank 64 for MolmoAct2.

\noindent\textit{AI Worker post-training.}
We follow the DROID training recipes of each baseline using the same AI Worker dataset.
$\pi_{0.5}$ is fully finetuned for 100k steps with a global batch size of 256.
GR00T-N1.7 is trained for 20k steps with a global batch size of 640 while keeping the VLM frozen.
MolmoAct2 is fully finetuned for one epoch with a global batch size of 256.

\raggedbottom
\section{Extended Experimental Results}\label{sec:extended_experiment}

\begin{figure}[!t]
    \centering
    \includegraphics[width=\linewidth]{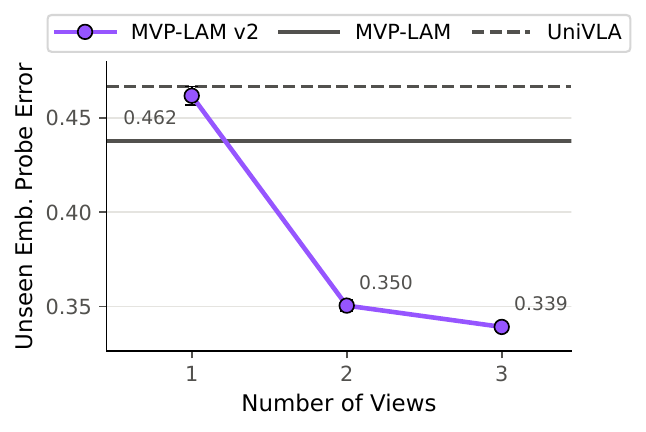}
    \caption{\textbf{Action prediction on an unseen embodiment.} Linear probing error as a function of the number of summarized views. Lower is better. Error bar refers to standard deviation across 4 random seeds.}
    \label{fig:mvp_lam_view}
\end{figure}

\subsection{Analysis of MVP-LAM v2}
\paragraph{Differences from MVP-LAM.}
MVP-LAM~\cite{mvp_lam} effectively learns action-centric latent actions through cross-viewpoint reconstruction.
However, it has two limitations when applied to recent VLA.
First, MVP-LAM requires a fixed number of viewpoints, limiting its applicability to heterogeneous video datasets.
It cannot directly incorporate single-view data, and datasets with more viewpoints must be restricted to the same number of views.
For example, when combining datasets with two and three viewpoints, the additional viewpoint in the three-view dataset must be discarded, reducing the amount of multi-view supervision available for training.
Second, MVP-LAM encodes each viewpoint separately, producing multiple per-view latent actions for the same underlying action.
Since the underlying action is shared across viewpoints, these separate latent actions make it difficult to define a unified supervision for multi-view VLA pretraining.
MVP-LAM v2 addresses these limitations through view-summarizing layers, which support a variable number of viewpoints and produce a single latent action shared across viewpoints. 

\paragraph{Action-centricity evaluation}
We evaluate the action-centricity of MVP-LAM v2 compared with previous latent action models, particularly MVP-LAM.
Following the linear probing protocols of \citet{mvp_lam} and \citet{laom}, we evaluate how accurately linear probes predict robot actions from the learned latent actions on an unseen embodiment.
As shown in \cref{fig:mvp_lam_view}, the probing error of MVP-LAM v2 decreases as the number of summarized views increases.
These results indicate that the view-summarizing layers effectively improve the action-centricity of latent actions by aggregating information from multiple viewpoints.
This property is particularly advantageous for VLA models that use multi-view observations, as MVP-LAM v2 provides a unified, action-centric latent action target for VLM pretraining.

\begin{figure}[!t]
    \centering
    \includegraphics[width=\linewidth]{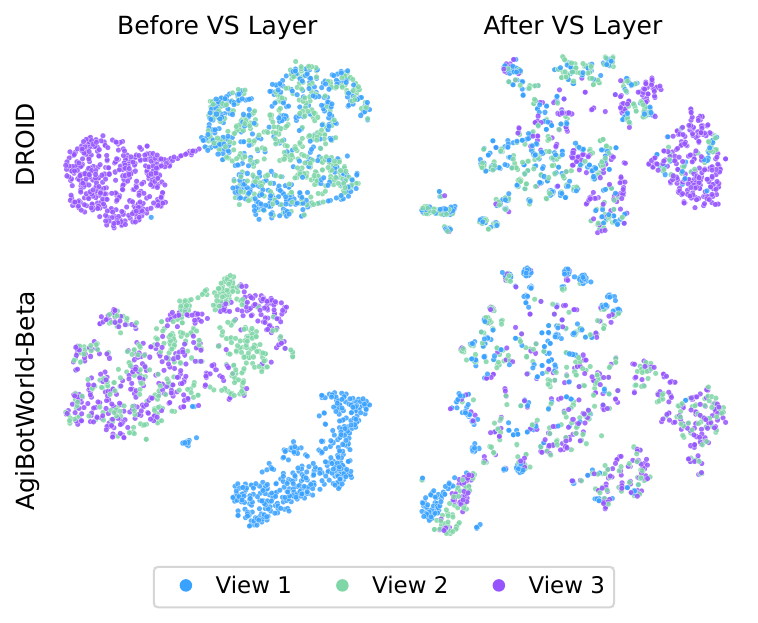}
    \caption{\textbf{Effect of view-summarizing layers on latent action consistency.} t-SNE visualizations of latent action embeddings before and after view summarization on DROID (top) and AgiBotWorld-Beta (bottom).
    Colors indicate different camera viewpoints.}
    \label{fig:view_tsne}
\end{figure}

\paragraph{Effect of view-summarizing layers in MVP-LAM v2.}
We qualitatively examine the effects of view summarization and sharing a summarized latent action across viewpoint-specific decoders using t-SNE visualizations in \cref{fig:view_tsne}.
Before view summarization, latent actions exhibit viewpoint-dependent clustering, with different viewpoints occupying largely separate regions.
After view summarization, latent actions from different viewpoints show greater overlap in both DROID and AgiBotWorld-Beta, suggesting reduced viewpoint-specific variation.
These observations are consistent with the linear probing results in \cref{fig:mvp_lam_view}, where incorporating more synchronized viewpoints improves action-centricity by capturing frame-to-frame changes shared across viewpoints.

\subsection{Analysis of \modelname{}}
\subsubsection{Finetuning Efficiency}
\begin{figure}[!t]
    \centering
    \includegraphics[width=\linewidth]{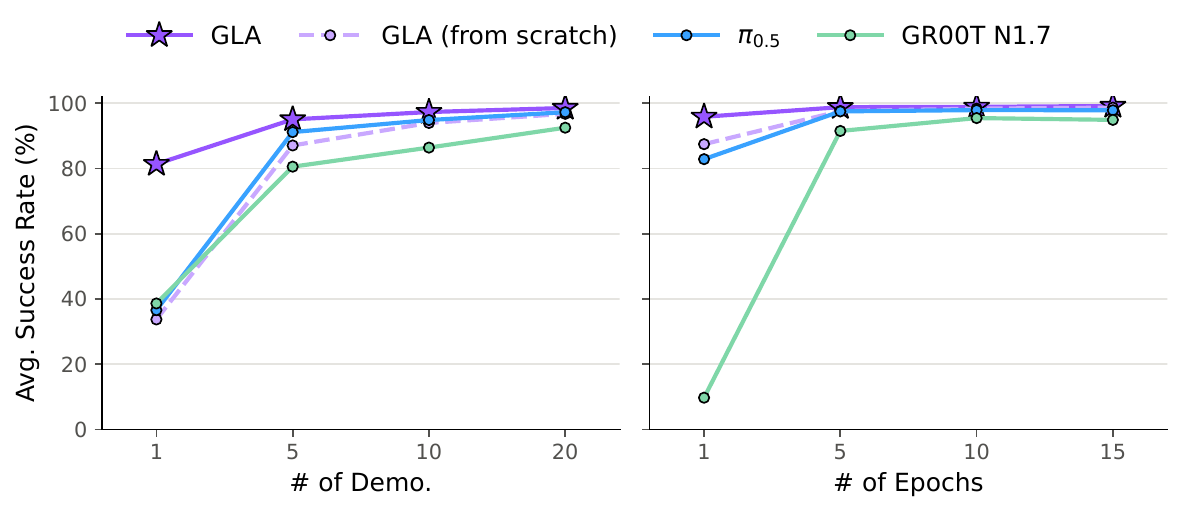}
    \caption{\textbf{Efficient task adaptation of \boldmodelname{}.}
    Average success rates across the four LIBERO suites.
    (Left) finetuning with $K$ demonstrations per task.
    (Right) finetuning on the full LIBERO dataset for a limited number of epochs.
    }
    \label{fig:libero_efficiency}
\end{figure}

One of the key capabilities of foundation models is the ability to adapt efficiently to diverse downstream tasks.
We examine the task adaptation efficiency of \modelname{} through task-specific finetuning.
We vary the number of demonstrations and finetuning epochs to evaluate data efficiency and training efficiency, respectively.
As shown in \cref{fig:libero_efficiency}, \modelname{} achieves the highest success rates in both low-data and limited-training-budget settings.
With only one demonstration per task, \modelname{} achieves over 80\% success, whereas all other models remain below 40\%, with the performance gap narrowing as more demonstrations become available.
These results demonstrate that \modelname{} can adapt to downstream tasks more efficiently than other generalist VLA policies.
Furthermore, the performance gap between \modelname{} and \modelname{} (from scratch), which share the same VLM backbone, indicates that the improved adaptation efficiency cannot be attributed to the VLM backbone alone.

\subsubsection{Robustness of novel camera viewpoints}
\begin{figure}[!t]
    \centering
    \includegraphics[width=\linewidth]{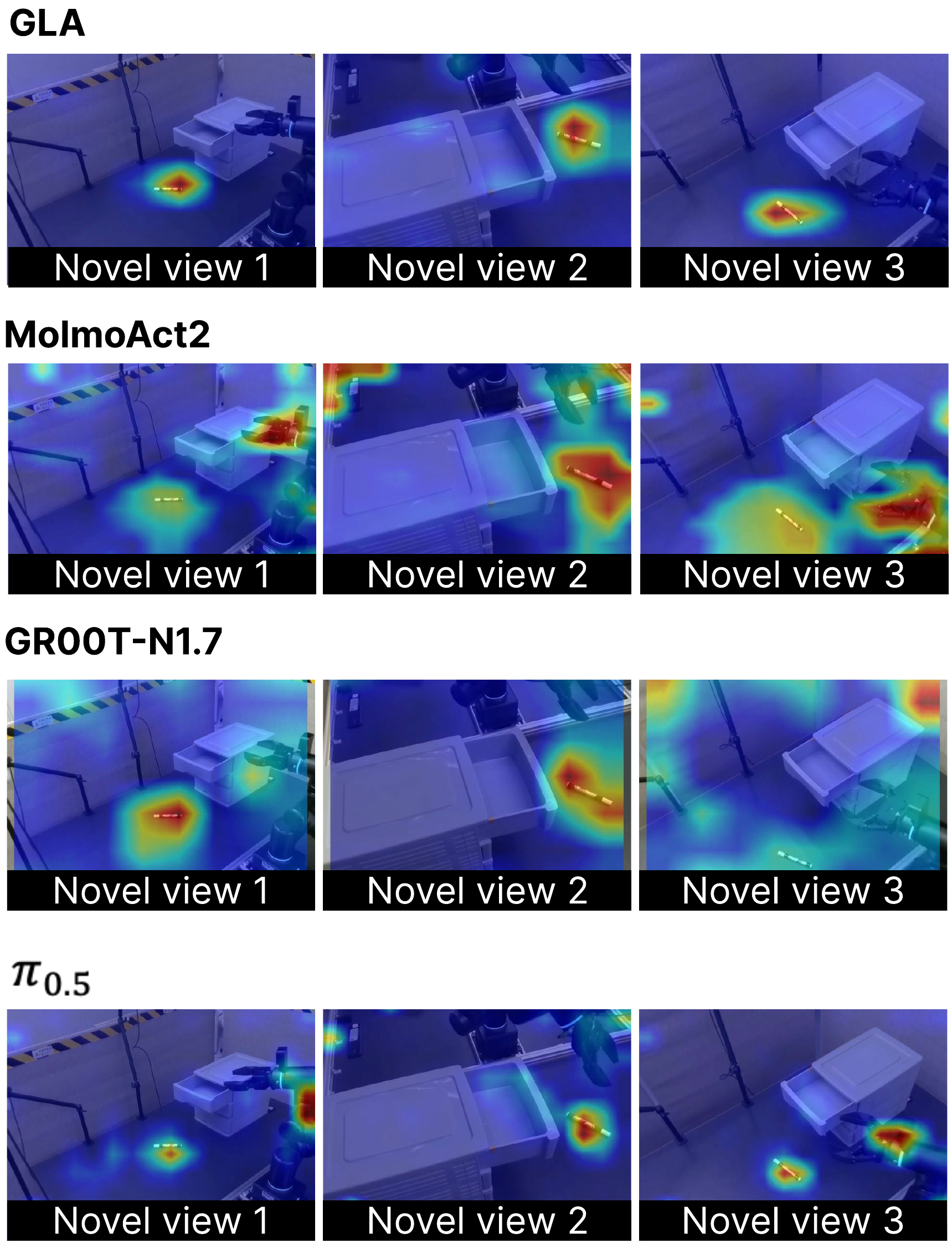}
    \caption{\textbf{Attention maps under novel camera viewpoints.} Visualization of attention maps from \modelname{} and baseline models on T1 across three unseen camera viewpoints.}
    \label{fig:attn_gla}
\end{figure}

We further investigate the robustness of \modelname{} to novel camera viewpoints on T1 through attention visualization.
As shown in \cref{fig:attn_gla}, \modelname{} attends to the target object even when the camera viewpoint changes.
We hypothesize that pretraining the VLM to predict view-consistent latent actions from MVP-LAM v2 encourages it to focus on action-relevant visual information shared across viewpoints, rather than relying on viewpoint-specific features.
This enables the model to predict the next motion from vision-language observations under novel camera viewpoints.

\raggedbottom
\section{Real-world evaluation}\label{sec:rw_eval}
\begin{figure*}[!t]
    \centering
    \includegraphics[width=\textwidth]{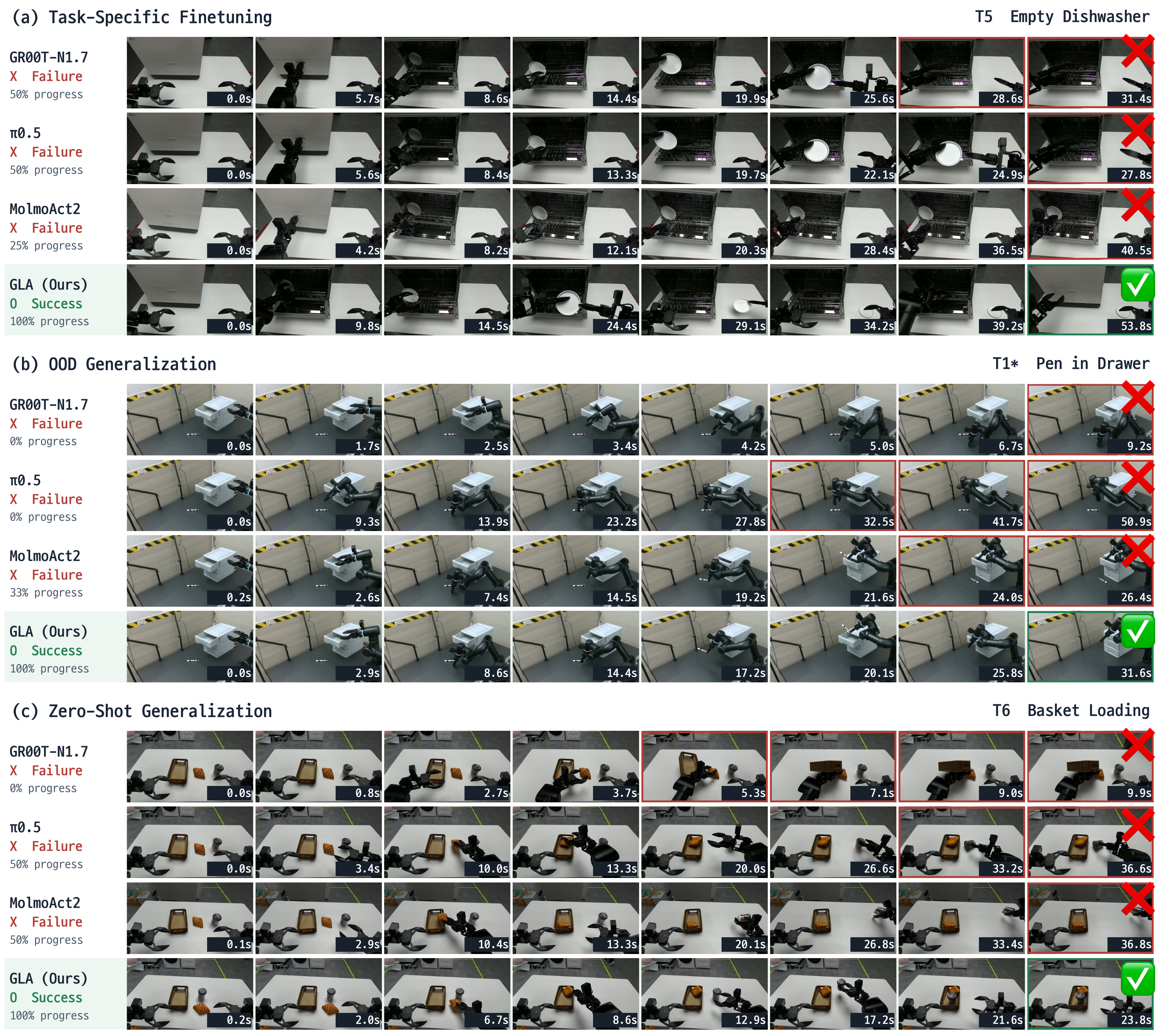}
    \caption{\textbf{Example real-world rollouts across three evaluation settings.}
    Each row shows eight frames from one selected trial and its final task progress.
    Red borders begin at the first displayed evidence of failure, or at the final frame when the task remains incomplete at the end.
    A green border marks the final frame of a successful trial.}
    \label{fig:rw_rollouts}
\end{figure*}

\subsection{Robot platforms}\label{rw_robot_details}
We use two robot platforms from ROBOTIS, shown in \cref{fig:rw_platforms}. On both robots, demonstrations are collected by leader--follower teleoperation at 15\,Hz, and every models are executed at the same rate.

\begin{itemize}
    \setlength{\itemsep}{2pt}
    \setlength{\topsep}{4pt}
    \item \textbf{OMY-F3M.} A 6-DoF single-arm manipulator driven by DYNAMIXEL-Y actuators with a 1-DoF gripper. It has front, side (Intel RealSense D435i), and wrist cameras (Intel RealSense D405), and all models take the three views as input. 
    We evaluate T1--T2 on this robot.
    \item \textbf{AI Worker.} A bimanual robot with two 7-DoF arms, a 1-DoF gripper on each arm, a 2-DoF head, a lift, and a mobile base. 
    It has a ZED stereo camera on the head and a camera on each wrist (Intel RealSense D405), and all models take the left head image and the two wrist images as input. 
    We evaluate T3--T9 on this robot.
\end{itemize}

\subsection{Evaluation protocol}\label{sec:detail_eval_protocol}
We quantitatively evaluate real-world manipulation performance using task progress, a fine-grained metric that measures the completion of individual subgoals rather than binary task success.
Each task is divided into equally weighted subgoals, and in tasks with multiple objects, placing each object at its target counts as one subgoal.
The progress of a trial is the percentage of completed subgoals, and we report its average over 10 trials per task.
A trial counts as a success only when all of its subgoals are completed.
All models are evaluated on the same set of initial scenes, and a human operator scores every trial using the criteria below. 
Let $k$ denote the total number of scored subgoals in a trial. 
Task progress is the fraction of those subgoals completed.
We visualize representative rollouts of \modelname{} and baselines in \cref{fig:rw_rollouts}.

\paragraph{Task-specific finetuning.}
Each model is finetuned on demonstrations of the target task and evaluated under the protocol above, with T1--T2 performed on OMY and T3--T5 on AI Worker.

\smallskip
\noindent\textbf{\task{1}.}

\begin{itemize}[beginpenalty=10000]
    \setlength{\itemsep}{2pt}
    \setlength{\topsep}{4pt}
    \item \textit{Instruction:} \textit{Put the pen in the drawer and close it.}
    \item \textit{Setup:} A plastic drawer is placed on the left side of the tabletop with its upper drawer pulled open. A marker pen lies in front of the drawer at a random position and orientation.
    \item \textit{Subgoals ($k=3$):} (1) Grasp the pen, (2) place it inside the drawer, and (3) close the drawer.
\end{itemize}

\noindent\textbf{\task{2}.}

\begin{itemize}[beginpenalty=10000]
    \setlength{\itemsep}{2pt}
    \setlength{\topsep}{4pt}
    \item \textit{Instruction:} \textit{Put all the clothes in the basket and the toys in the yellow box.}
    \item \textit{Setup:} Two baskets for clothing and a yellow toy box are placed on the left side of the tabletop, and both already contain other items. Those target objects, which contain socks, towels, lego bricks and toys, are scattered on the table.
    \item \textit{Subgoals ($k=6$):} Each object placed in its correct container (clothing in the basket, toys in the yellow box).
\end{itemize}

\noindent\textbf{\task{3}.}

\begin{itemize}[beginpenalty=10000]
    \setlength{\itemsep}{2pt}
    \setlength{\topsep}{4pt}
    \item \textit{Instruction:} \textit{Pick up the towel and place it in the basket.}
    \item \textit{Setup:} A white towel is placed inside a front-loading dryer together with a dark towel, which must be left in the drum.
    \item \textit{Subgoals ($k=3$):} (1) Take the white towel out of the dryer with the left hand, (2) hand it over to the right hand, and (3) place it in the basket.
\end{itemize}

\noindent\textbf{\task{4}.}

\begin{itemize}[beginpenalty=10000]
    \setlength{\itemsep}{2pt}
    \setlength{\topsep}{4pt}
    \item \textit{Instruction:} \textit{Put the vegetables in the basket.}
    \item \textit{Setup:} Six toy vegetables are scattered on the tabletop around a basket at the center of the workspace.
    \item \textit{Subgoals ($k$ = the number of vegetables):} Each vegetable placed in the basket counts as one subgoal.
\end{itemize}

\noindent\textbf{\task{5}.}

\begin{itemize}[beginpenalty=10000]
    \setlength{\itemsep}{2pt}
    \setlength{\topsep}{4pt}
    \item \textit{Instruction:} \textit{Take the plates out of the dishwasher.}
    \item \textit{Setup:} A plate is placed in the dishwasher, and the dishwasher door is closed.
    \item \textit{Subgoals ($k=4$):} (1) Open the dishwasher, (2) take out the plate, (3) place the plate on the table, and (4) close the dishwasher. The hand-to-hand transfer is not scored separately.
\end{itemize}

\paragraph{Out-of-distribution generalization.}
OOD trials use the task-specific checkpoints without further training and the criteria of the corresponding in-distribution task.
T1* evaluates T1 under novel camera viewpoints, while T4* and T5* evaluate T4 and T5 in a novel environment.

\smallskip
\noindent\textbf{T1*. Novel views.}

\begin{itemize}[beginpenalty=10000]
    \setlength{\itemsep}{2pt}
    \setlength{\topsep}{4pt}
    \item \textit{Change:} Either the front or side camera is repositioned to one of three novel viewpoints.
    \item \textit{Instruction and subgoals:} Same as T1.
\end{itemize}

\noindent\textbf{T4*. Novel environment.}

\begin{itemize}[beginpenalty=10000]
    \setlength{\itemsep}{2pt}
    \setlength{\topsep}{4pt}
    \item \textit{Change:} The novel environment changes the target objects and tabletop setup. A separate lift perturbation raises the lift by 7\,cm relative to the nominal ready pose.
    \item \textit{Instruction and subgoals:} Same as T4.
\end{itemize}

\noindent\textbf{T5*. Novel environment.}

\begin{itemize}[beginpenalty=10000]
    \setlength{\itemsep}{2pt}
    \setlength{\topsep}{4pt}
    \item \textit{Change:} The plate, tabletop height, and initial head and lift configuration differ from the training setup.
    \item \textit{Instruction and subgoals:} Same as T5.
\end{itemize}

\begin{figure}[!t]
    \centering
    \includegraphics[width=\linewidth]{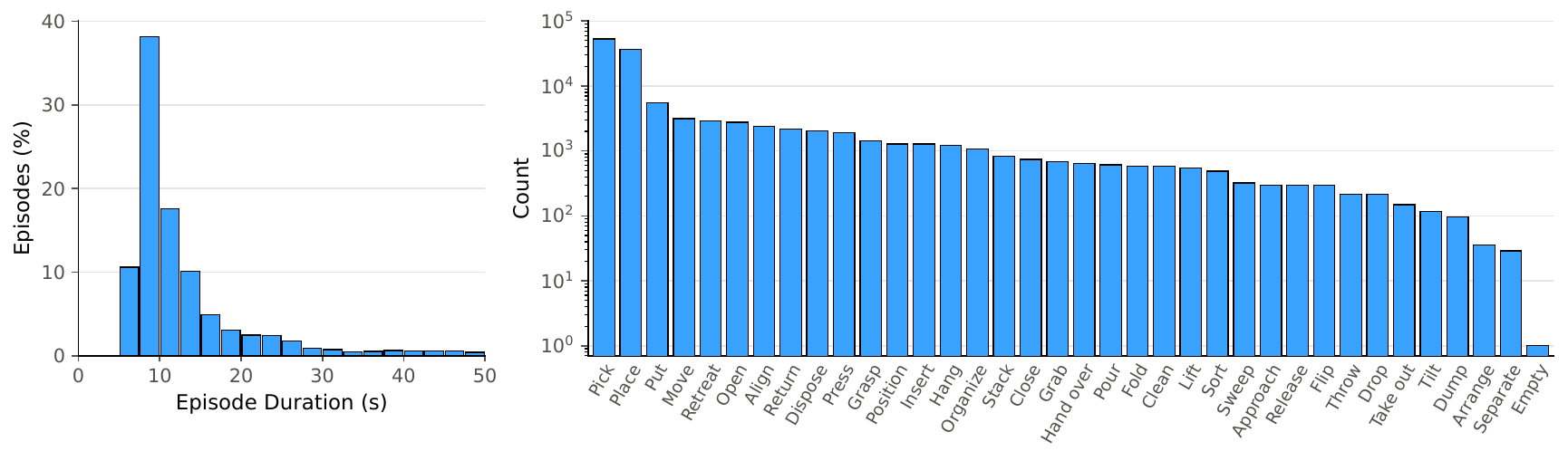}
    \caption{\textbf{AI Worker post-training dataset statistics.} 
    (a) Distribution of episode durations and (b) number of episodes per skill on a logarithmic scale.}
    \label{fig:ai_worker_data}
\end{figure}

\paragraph{Zero-shot generalization.}
We post-train \modelname{} on approximately 300 hours of multi-task AI Worker data, as shown in \cref{fig:ai_worker_data}.
The post-training data exclude demonstrations of T6--T9 and the evaluation objects and environments. 
We deploy the resulting checkpoint directly on these held-out tasks.

\smallskip
\noindent\textbf{\task{6}.}

\begin{itemize}[beginpenalty=10000]
    \setlength{\itemsep}{2pt}
    \setlength{\topsep}{4pt}
    \item \textit{Instruction:} \textit{Put the bread and cup in the basket}
    \item \textit{Setup:} The bread and cup start on the tabletop next to a basket.
    \item \textit{Subgoals ($k=2$):} Each item placed successfully in the basket.
\end{itemize}

\noindent\textbf{\task{7}.}

\begin{itemize}[beginpenalty=10000]
    \setlength{\itemsep}{2pt}
    \setlength{\topsep}{4pt}
    \item \textit{Instruction:} \textit{Clean up the toys.}
    \item \textit{Setup:} Several toys are placed on the tabletop with a toy box.
    \item \textit{Subgoals ($k$ = number of toys):} Each toy placed successfully in the toy box.
\end{itemize}

\noindent\textbf{\task{8}.}

\begin{itemize}[beginpenalty=10000]
    \setlength{\itemsep}{2pt}
    \setlength{\topsep}{4pt}
    \item \textit{Instruction:} \textit{Pick up the apple and the bottle and place them into the basket}
    \item \textit{Setup:} An apple and a water bottle are placed on the tabletop with a picnic basket.
    \item \textit{Subgoals ($k=2$):} Each item placed in the picnic basket.
\end{itemize}

\noindent\textbf{\task{9}.}

\begin{itemize}[beginpenalty=10000]
    \setlength{\itemsep}{2pt}
    \setlength{\topsep}{4pt}
    \item \textit{Instruction:} \textit{Pick up the doll, put it in the drawer and close it.}
    \item \textit{Setup:} A doll and a drawer are placed on the tabletop.
    \item \textit{Subgoals ($k=3$):} (1) Pick up the doll, (2) place it in the drawer, and (3) close the drawer.
\end{itemize}

\clearpage

\end{document}